\documentclass[11pt]{article}

\usepackage{algorithm}
\usepackage{algpseudocode}
\usepackage[preprint]{acl}
\usepackage{times}
\usepackage{latexsym}
\usepackage[T1]{fontenc}
\usepackage[utf8]{inputenc}
\usepackage{microtype}
\usepackage{amsmath,amssymb,amsthm}
\usepackage{graphicx,booktabs}

\newtheorem{theorem}{Theorem}
\newtheorem{proposition}[theorem]{Proposition}

\title{Which Response Should We Label?\\
Evaluating Best-of-$N$ Across Generation Budgets}

\newcommand{\affnum}[1]{\textsuperscript{#1}}

\author{%
  \parbox{0.98\textwidth}{%
    \centering\normalsize\bfseries
    \begin{NoHyper}%
    Kang Liu\affnum{1,2}\quad
    Jianchen Hu\affnum{2}\thanks{Corresponding authors: Jianchen Hu and Bohao Qu.\newline
      Contact: \texttt{horace89@xjtu.edu.cn} (Jianchen Hu).}\quad
    Yang Liu\affnum{3}\quad
    Biao Yuan\affnum{4}\quad
    Suyan Li\affnum{5}\quad
    Siqi Xiong\affnum{6}\\[2pt]
    Wei Peng\affnum{2}\quad
    Changwen Huang\affnum{7}\quad
    Yonglan Yang\affnum{8}\quad
    Bohao Qu\affnum{9}\footnotemark[1]\quad
    Haiyan Yin\affnum{9}\quad
    Zhan Sun\affnum{10}%
    \end{NoHyper}\\[6pt]
    \normalfont\small
    \affnum{1}School of Future Technology, Xi'an Jiaotong University\\
    \affnum{2}School of Automation Science and Engineering, Xi'an Jiaotong University\\
    \affnum{3}School of Computer Science and Engineering, University of New South Wales\\
    \affnum{4}School of Computer Science and Technology, Anhui University\\
    \affnum{5}Department of Computer Science, National University of Singapore\\
    \affnum{6}Faculty of Engineering, The Hong Kong Polytechnic University\\
    \affnum{7}National Innovation Platform (Center) for Industry-Education \\
    Integration of Energy Storage Technology, Xi'an Jiaotong University\\
    \affnum{8}School of Environment, Education and Development, University of Manchester\\
    \affnum{9}Center for Frontier AI Research (CFAR), A*STAR\\
    \affnum{10}School of Integrated Circuits, Huazhong University of Science and Technology%
  }%
}

\begin{document}
\maketitle

\begin{abstract}
Best-of-$N$ inference selects the highest-scoring response from $N$ candidates, but evaluating how accuracy scales with $N$ is costly when verification requires human judgment. Given a ranked candidate pool for each question, we study which single response to verify so that the same labels accurately estimate the entire curve. Using each rank's winning probability across budgets, we set fixed verification probabilities before labeling and reweight observed labels or prediction residuals for unbiased estimation. Among unbiased estimators in a rank-only population model with binary labels, active verification reduces the labels required for a given worst-case per-budget variance from linear to logarithmic in the pool size, with a matching lower bound even for adaptive strategies. We also design a precomputed mixture of Best-of-\(k\) selection rules over logarithmically many subset sizes that attains the optimal logarithmic rate. Experiments on mathematical reasoning and news summarization show substantial precision gains over uniform verification at the same labeling cost.
\end{abstract}

\section{Introduction}
\label{sec:intro}

Best-of-$N$ inference generates $N$ responses to a question
and returns the one with the highest reward score
\citep{stiennon2020,lightman2024}. Increasing the budget from
one response to eight may improve accuracy enough to justify
the extra computation, whereas a further increase to 64 may
yield little benefit or even reduce accuracy if the scorer
favors incorrect responses \citep{gao2023,huang2025}.
Deciding how much compute to spend therefore requires
evaluating accuracy across a range of generation budgets.

Multiple budgets can be evaluated from a shared candidate
pool \citep{nakano2021}. Suppose we generate and score 64
responses per question. To evaluate Best-of-8, we can draw
eight responses uniformly without replacement and check
whether the highest-scoring one is correct. While the scorer
readily identifies the winner, verifying its correctness may
require an expert to read the entire solution
\citep{lightman2024}. If we can verify only one response per
question, \textit{which response should we choose so that
the same labels yield accurate estimates across all budgets?}

BoN-DR \citep{schweisthal2026} shows that one uniformly
sampled label per question can be reused to estimate
performance at multiple budgets. Uniform verification is
natural for Best-of-1, where every candidate is equally
likely to be returned. For Best-of-64, however, the top-ranked
response always wins, yet uniform verification reaches it
only once every 64 questions on average. Conversely, verifying
only the top response leaves the accuracy of the remaining
candidates unknown. When the full ranking is available before
labeling, we can use it to balance these competing demands.

\begin{figure*}[ht]
  \centering
  \includegraphics[width=0.9\textwidth]{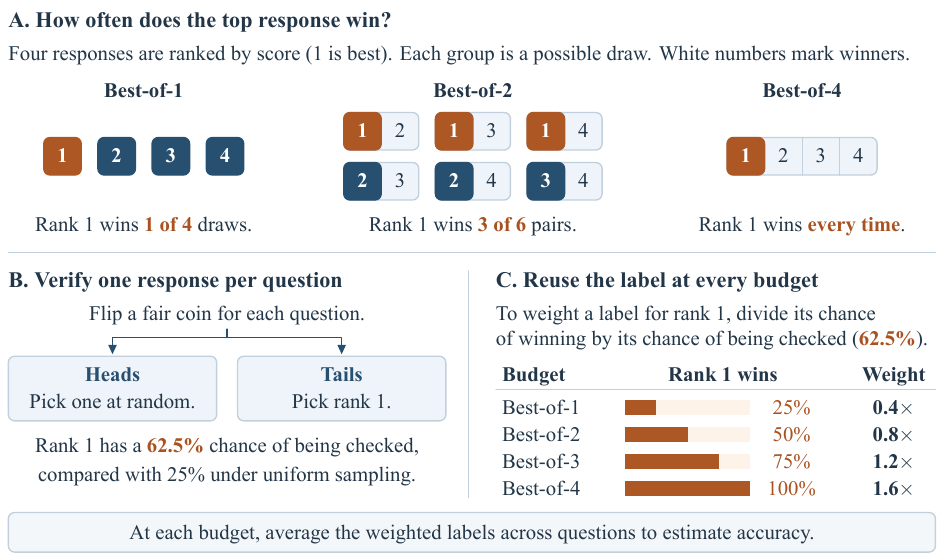}
  \caption{Active verification with four candidate responses.
  The top-ranked response is verified more often because it
  wins more frequently at larger budgets. Budget-specific
  weights allow the same labels to be reused across budgets.}
  \label{fig:verification-mechanism}
\end{figure*}

Our approach assigns verification probabilities according to
how often each rank wins across budgets.
Figure~\ref{fig:verification-mechanism} illustrates the idea
with four responses. We flip a fair coin to decide whether to
verify a uniformly drawn response or the top-ranked one.
Although selection uses only Best-of-1 and Best-of-4, the same
labels also allow us to evaluate Best-of-2 and Best-of-3. More
generally, we draw a subset size from a precomputed
distribution, sample that many responses uniformly without
replacement, and verify the highest-scoring one. At each
evaluation budget, we weight the observed label by the ratio
of its winning probability to its verification probability.
Averaging over questions yields an unbiased accuracy estimate,
and the same weights apply to prediction residuals when a
calibrator is available \citep{schweisthal2026}.

Our contributions are twofold.

\noindent\textbf{1) Optimal precision.}
We study a rank-only population model with one binary label
per question. To maintain a given worst-case estimation
precision at every budget, the required number of labels
grows linearly with the pool size under uniform verification,
but only logarithmically under active verification. We derive
the optimal leading constant and prove a matching lower bound
for all unbiased methods, including strategies that adapt
their verification choices to earlier labels.

\noindent\textbf{2) A near-optimal structured design.}
We achieve this optimal rate by mixing Best-of-$k$ selection
rules over logarithmically many subset sizes, with mixing
probabilities that depend only on the pool size and are
computed before labeling. With 64 candidates, just seven
subset sizes support evaluation at every budget from 1 to 64
while increasing the worst-case variance coefficient by less
than $0.011\%$ over unrestricted optimization across all 64
ranks.

\section{Related work}
\label{sec:related}

\paragraph{Best-of-$N$ evaluation.}
Reward models are often evaluated by the accuracy of the
responses they select \citep{lightman2024,liu2025}. As larger
pools concentrate selection on extreme scores, proxy errors
can cause accuracy to peak and then decline
\citep{gao2023,huang2025,gui2026}. To trace this curve from
a single fully labeled pool, WebGPT weights each rank by its
probability of winning at each budget \citep{nakano2021}.
BoN-DR extends this reuse to obtain unbiased estimates from
one passively collected label per question
\citep{schweisthal2026}. We study which rank to verify when
the full ranking is available before labeling.

\paragraph{Active evaluation.}
Active testing reduces labeling costs by selecting informative
test examples \citep{kossen2021}. In NLP evaluation,
differences between systems' outputs for the same input and
disagreement among automatic metrics can identify inputs worth
sending for human review \citep{zouhar2025,purificato2026}.
Automatic scores can also predict human judgments, with a
small set of labels used to correct prediction errors
\citep{chaganty2018,gao2026}, a strategy that can be combined
with active sampling \citep{ashouritaklimi2026}. We retain
every test question and select one response within its
candidate pool. Since each rank's winning probability at
each budget is known in advance, the verification distribution
can be fixed before labeling and combined with score-based
calibration.

\paragraph{Multi-target sampling.}
When the same observations are used to compare several
ranking systems or evaluate several policies, the sampling
distribution must serve all targets \citep{schnabel2016,chen2025}.
Minimizing the largest estimation variance across targets
has been studied for data collection in off-policy evaluation
and for proposal selection in multiple importance sampling
\citep{tucker2023,roy2024}. \citet{beh2026} further characterize
optimal sampling distributions for estimating several
expectations at once. Building on this minimax framework,
we exploit the winning-rank distribution induced by
Best-of-$N$ sampling without replacement to characterize
how optimal estimation precision scales with pool size
and quantify the cost of restricting verification to a
small set of subset sizes.

\section{One-label estimation}
\label{sec:estimation}

We estimate the entire accuracy curve from one verified response
per question. The key is to compare how often that response
would win at each budget with how often we verify it.

\subsection{Winning ranks}

Fix a test set of $m$ questions, each with $L$ responses ranked
by decreasing proxy score, with rank~1 highest. Let
$Y_{i,r}\in\{0,1\}$ indicate whether the response at rank $r$
on question $i$ is correct; the same formulas apply to bounded
ratings $Y_{i,r}\in[0,1]$. We first condition on a single tie
order chosen independently of the labels and verification draw
and held fixed across budgets.

At budget $n\in\{1,\ldots,L\}$, we draw $n$ responses uniformly
without replacement and return the highest-ranked one. With
$L=4$ and $n=2$, there are six equally likely pairs. Rank~1
wins in all three pairs that include it. Rank~2 wins only when
paired with rank~3 or~4, and rank~3 wins only when paired with
rank~4. The four winning probabilities are therefore $1/2$,
$1/3$, $1/6$, and $0$. We know these probabilities before
observing any labels.

Rank $r$ wins if the subset contains that response and $n-1$
of the $L-r$ lower-ranked responses. Its winning probability is
\begin{equation}
  W_{n,r}={\binom{L-r}{n-1}}/{\binom{L}{n}},
  \label{eq:winner}
\end{equation}
where the numerator is zero if $L-r<n-1$. If we knew all the
labels, we could compute the expected accuracy on the fixed
pools by weighting each response by its chance of winning
\citep{nakano2021},
\begin{equation}
  V_n=\frac{1}{m}\sum_{i=1}^{m}\sum_{r=1}^{L}W_{n,r}Y_{i,r}.
  \label{eq:value}
\end{equation}
Thus $V_1$ is the mean accuracy of all responses and $V_L$ is
the mean accuracy of the top-ranked responses.

If the pool consists of independent draws from the same
generator conditional on the question, a uniform subset
of size $n$ has the same distribution as $n$ fresh draws
after averaging over pools. For mixed-generator pools,
$V_n$ evaluates the specified subset policy on the
available candidates.
\subsection{Label reuse}

Suppose we can verify only one response per question. For each
question $i$, we independently draw a rank $R_i\sim q$ and
observe $Y_{i,R_i}$. During deployment, rank $r$ wins with
probability $W_{n,r}$ at budget $n$. During evaluation, we
verify it with probability $q_r$, which is the same across
budgets. We require $q_r>0$ for all $r$ because every rank
can win at $n=1$.

Weighting each observed label by the ratio of its winning
probability to its verification probability gives the
inverse-probability estimator \citep{horvitz1952}
\begin{equation}
  \widehat V_n=\frac{1}{m}\sum_{i=1}^{m}
  \frac{W_{n,R_i}}{q_{R_i}}\,Y_{i,R_i}.
  \label{eq:ipw}
\end{equation}
We reuse the same $m$ labels for all $L$ budgets. Only the
numerator of the weight changes with $n$.

Under uniform verification, rank~2 in the four-response
example receives weight $(1/3)/(1/4)=4/3$ at $n=2$ and zero
at $n=4$, when only rank~1 can win.

Holding the pools and labels fixed and averaging over the
verification draw gives
\[
  \mathbb{E}_{R_i}\!\left[\frac{W_{n,R_i}}{q_{R_i}}Y_{i,R_i}\right]
  =\sum_{r=1}^{L}W_{n,r}Y_{i,r}.
\]
Hence $\mathbb{E}[\widehat V_n]=V_n$ for every $n$.

For a target that averages over uniform tie orders, we instead average
$W_{n,r}$ and $q_r$ separately within each tie group. We sample
using the averaged verification probabilities and weight each label
by the ratio of the two averages
(Appendix~\ref{app:ties}).

\subsection{Residual correction}

The random weights in Eq.~\eqref{eq:ipw} can introduce variability
even when every response is correct. If we can predict correctness
well, we can apply these weights to small prediction errors.
Let $h_{i,r}$ predict $Y_{i,r}$ and define the residual
$e_{i,r}=Y_{i,r}-h_{i,r}$.
Substituting these predictions into Eq.~\eqref{eq:value}
and correcting the resulting accuracy estimate with the
observed residual gives the doubly robust estimator
\citep{dudik2011},
\begin{equation}
\begin{aligned}
  \widehat V_n^{\mathrm{DR}}
  =\frac{1}{m}\sum_{i=1}^{m}\biggl[
  \sum_{r=1}^{L}W_{n,r}h_{i,r}
  +\frac{W_{n,R_i}}{q_{R_i}}e_{i,R_i}\biggr].
\end{aligned}
\label{eq:dr}
\end{equation}
Setting $h_{i,r}=0$ recovers Eq.~\eqref{eq:ipw}. Uniform verification
with calibrated proxy scores recovers fixed-pool BoN-DR
\citep{schweisthal2026}.

For fixed $q$, the weighted residual corrects the prediction error
in expectation as long as each question's predictions are independent
of its own verification draw. Cross-fitting by question meets this
condition by training the predictor on other folds. The estimates
remain unbiased, although errors across questions can be correlated.

When $h$ and $q$ are fixed before the independent verification
draws, the variance conditional on the pools, labels, and
predictions is
\begin{equation}
\begin{aligned}
  \operatorname{Var}(\widehat V_n^{\mathrm{DR}})
  =\frac{1}{m^2}&\sum_{i=1}^{m}\biggl[
  \sum_{r=1}^{L}\frac{W_{n,r}^2}{q_r}e_{i,r}^{\,2}\\
  &-\biggl(\sum_{r=1}^{L}W_{n,r}e_{i,r}\biggr)^2\biggr].
\end{aligned}
\label{eq:variance}
\end{equation}
If we use an independent calibration set to choose both $h$ and
$q$, the estimator remains unbiased and Eq.~\eqref{eq:variance}
holds conditional on that set.

Without calibration data, we can set $h_{i,r}=1/2$. Then
$e_{i,r}^2=1/4$ for binary labels and $e_{i,r}^2\leq 1/4$
for any rating in $[0,1]$. The second line of
Eq.~\eqref{eq:variance} subtracts a squared mean, so omitting
it gives an upper bound,
\begin{equation}
  \operatorname{Var}(\widehat V_n^{\mathrm{DR}})
  \leq \frac{1}{4m}\sum_{r=1}^{L}\frac{W_{n,r}^2}{q_r}.
  \label{eq:bound}
\end{equation}
This bound depends only on known probabilities, so we can
compare verification rules before collecting labels.
A rank contributes more to the bound when it wins often at
budget $n$ but is rarely verified.

\section{Verification design}
\label{sec:design}

\subsection{Optimal rank probabilities}

Section~\ref{sec:estimation} shows how to obtain unbiased
estimates at every budget. Their precision depends on which
responses we verify. Verifying the top response more often
helps us estimate Best-of-$L$ but leaves fewer labels for the
other ranks.

For the midpoint prediction $h_{i,r}=1/2$, the bound in
Eq.~\eqref{eq:bound} has a common factor $1/(4m)$.
We call the remaining sum the variance coefficient at budget
$n$. We choose $q$ to minimize the largest
coefficient across budgets $1,\ldots,L$ \citep{tucker2023,beh2026},
\begin{equation}
\label{eq:design}
  C(q)=\max_n\sum_r\frac{W_{n,r}^2}{q_r},
  \; C_L=\min_{q\in\Delta_L} C(q).
\end{equation}
Here $\Delta_L$ is the probability simplex over $\{1,\ldots,L\}$.
The term for $n=1$ ensures that any design with
finite $C(q)$ covers every rank.

To find this allocation, we first consider a weighted average
of the coefficients. Let $\lambda_n$ be the weight on budget $n$,
with $\lambda\in\Delta_L$, and define
\[
  a_r(\lambda)=\sqrt{\sum_{n=1}^L\lambda_n W_{n,r}^2}.
\]
The weighted average is $\sum_r a_r(\lambda)^2/q_r$.
By Cauchy--Schwarz, it is at least $(\sum_r a_r(\lambda))^2$.
Equality requires $q_r$ to be proportional to $a_r(\lambda)$.
No weighted average can exceed the largest coefficient, so each
choice of $\lambda$ gives a lower bound on $C_L$.
The tightest bound is exact (Appendix~\ref{app:optimal}), giving
\begin{equation}
\label{eq:dual}
\begin{aligned}
  C_L &= \max_{\lambda\in\Delta_L}
         \Bigl(\sum_{r=1}^L a_r(\lambda)\Bigr)^2,\\
  q_r^\star &= \frac{a_r(\lambda^\star)}
                    {\sum_{s=1}^L a_s(\lambda^\star)},
\end{aligned}
\end{equation}
where $\lambda^\star$ maximizes the first expression.
By complementary slackness, only budgets attaining $C_L$ under
$q^\star$ receive positive weight. Any weight on a smaller
coefficient pulls the average below $C_L$.

In the four-response example, the only positive budget weights
are $\lambda_1^\star=2/5$ and $\lambda_4^\star=3/5$.
Equation~\eqref{eq:dual} gives
\[
  q^\star=(5/8,\;1/8,\;1/8,\;1/8).
\]
Under uniform verification, Best-of-4 has the largest
coefficient, $1/q_1=4$, because only rank~1 can win.
The optimal rule verifies rank~1 five times as often as each
other rank while still covering all ranks for Best-of-1.
This brings both endpoint coefficients to $8/5$, with smaller
values at $n=2 ~\text{and}~3$.

\subsection{Minimax precision}

We next show that $C_L/(4m)$ is the exact minimax variance in
a population model. Section~\ref{sec:estimation} held the test
set and candidate pools fixed. We now draw $m$ questions and
their pools independently from a common population. Let
$\theta_r$ be the probability that the response at rank $r$ is
correct. Averaging $V_n$ over these draws gives the population
accuracy $\mu_n=\mathbb{E}[V_n]=\sum_r W_{n,r}\theta_r$.
The variance now includes variation from drawing questions
and pools as well as choosing responses to verify.

We still verify one response per question. In the rank-only
model, the evaluator chooses the next rank using only previously
observed ranks and binary labels, together with its own randomness.
We compute the variance at each budget separately, then take
the largest value over budgets and possible rank accuracies $\theta$.

\begin{theorem}[Minimax variance]\label{thm:minimax}
Among rank-only methods that estimate $\mu_1,\ldots,\mu_L$
without bias for every $\theta\in[0,1]^L$ using $m$ binary
labels, the smallest worst-case per-budget variance is
\({C_L}/{4m}.\)
Drawing ranks independently from $q^\star$ and using
$h_{i,r}=1/2$ in Eq.~\eqref{eq:dr} attains this value.
The lower bound holds even for strategies that adapt their
choice of rank to earlier labels.
\end{theorem}

Consider a population where every rank has accuracy $1/2$.
Let $\bar q_r$ be the expected fraction of labels the evaluator
assigns to rank $r$ in this population. Even for an adaptive
strategy, unbiasedness under small changes in the rank accuracies
implies a variance of at least $(4m)^{-1}\sum_r W_{n,r}^2/\bar q_r$
at budget $n$. Since the same allocation serves all budgets,
the largest of these lower bounds is at least $C_L/(4m)$.

In this population, the midpoint prediction gives errors of
$+1/2$ and $-1/2$ with equal probability at every rank.
At budget $n$, the weighted residual has mean $\mu_n-1/2$.
Here $\mu_n=1/2$ at every budget, so the term
$(\mu_n-1/2)^2/m$ subtracted in the variance of the sample
mean vanishes.
With $q^\star$, the largest variance is therefore exactly
$C_L/(4m)$ (Appendix~\ref{app:adaptive}).

Under uniform verification the coefficient is
$L\sum_r W_{n,r}^2\le L$, with equality at $n=L$.
At this budget, with a fixed tie order and midpoint prediction,
Eq.~\eqref{eq:variance} gives $(L-1)/(4m)$ conditional on the
binary labels. When $\theta_1=1/2$, the mean of the $m$ top
labels varies across samples with variance $1/(4m)$.
The law of total variance gives $L/(4m)$ for the population
target. The next result quantifies the gain from optimizing $q$.

\begin{theorem}[Sharp logarithmic rate]\label{thm:log}
As $L\to\infty$,
\begin{equation}
\label{eq:log}
\begin{aligned}
  C_L &= \left(\tfrac14+o(1)\right)\log L,\\
  \frac{C_L}{4m} &= (1+o(1))\frac{\log L}{16m},
\end{aligned}
\end{equation}
where $\log$ denotes the natural logarithm.
\end{theorem}

For unbiased estimates, mean squared error equals variance.
To keep this error below a fixed threshold at every budget in
the worst case, uniform verification requires the number of
labels to grow linearly with $L$. Under $q^\star$, it need
only grow logarithmically.

To see why a logarithm appears, consider a pool of 64 responses.
The expected winning rank is $(L+1)/(n+1)$, about 7 for
Best-of-8 and 6.5 for Best-of-9. A label useful for one budget
is often useful for the other. Doubling the budget from 8 to 16
and then to 32 moves the expected winner to about rank 4 and
then rank 2. Only logarithmically many such doublings separate
1 and $L$. Appendix~\ref{app:log} establishes the leading
constant through matching upper and lower bounds.

\subsection{Dyadic subset sampling}

In the four-response example, a fair coin suffices to implement
the optimal design. We verify a uniformly drawn response on
heads and the top response on tails. The top response is
verified with probability $1/2+(1/2)(1/4)=5/8$, and each other
response with probability $1/8$. Mixing Best-of-1 and Best-of-4
thus reproduces $q^\star$ exactly. For larger pools we restrict
the mixture to a logarithmic number of subset sizes.

Let $\mathcal K_L$ contain all powers of two up to $L$, together
with $L$ itself. We draw a subset size $k$ with probability
$p_k$, sample $k$ responses uniformly without replacement, and
verify the highest-ranked one. In the coin example,
$p_1=p_4=1/2$. These are the probabilities we use for sampling,
while $\lambda^\star$ weights budgets in the optimization.

Given $k$, rank $r$ wins the subset and is verified with
probability $W_{k,r}$ by Eq.~\eqref{eq:winner}. Averaging over
subset sizes gives its overall verification probability
\[
  q_r(p)=\sum_{k\in\mathcal K_L}p_k W_{k,r}.
\]
With the full ranking available, we can draw a rank
directly from either $q^\star$ or $q(p)$. The mixture
restricts how we specify the verification probabilities.
For $L=64$, seven mixing weights determine the
probabilities of all 64 ranks, each of which remains
eligible for verification. Since rank \(L\) can win only when \(k=1\), any mixture with finite worst-case variance coefficient must have \(p_1>0\).

The subset size $k$ used for verification can differ from the
budget $n$ we evaluate. Suppose we draw $k=4$ of 64 responses
and verify the response ranked second in the full pool.
To evaluate Best-of-10, we give its label weight $W_{10,2}/q_2(p)$.
The denominator accounts for every subset size that could have
led us to verify rank~2. In this way, seven subset sizes let us
evaluate all 64 budgets, including $n=10$.

We choose the mixing probabilities to minimize the largest
variance coefficient across all budgets,
\begin{equation}
\label{eq:mix}
  C_L^{\mathrm{mix}}
  =\min_{p\in\Delta_{|\mathcal K_L|}}
    \max_{1\le n\le L}\sum_{r=1}^L\frac{W_{n,r}^2}{q_r(p)}.
\end{equation}
We solve Eq.~\eqref{eq:mix} once per pool size before collecting
any labels (Appendix~\ref{app:dyadic}).

\begin{proposition}[Dyadic design]\label{prop:dyadic}
For every $L\ge 2$,
\begin{equation}
\label{eq:rate}
  C_L\le C_L^{\mathrm{mix}}\le 2|\mathcal K_L|.
\end{equation}
For $L=64$, the seven sizes $1,2,4,8,16,32,64$ satisfy
\begin{equation}
\label{eq:certificate}
  \frac{C_{64}^{\mathrm{mix}}}{C_{64}}-1 < 0.011\%.
\end{equation}
\end{proposition}

For each $n$, choose a power of two $k$ with $k\le n<2k$.
Conditional on including rank $r$, its chance of winning can
only decrease as the subset grows. Hence
$W_{n,r}\le(n/k)W_{k,r}\le 2W_{k,r}$. Even equal mixing weights
give $q_r(p)\ge W_{k,r}/|\mathcal K_L|$, which yields
Eq.~\eqref{eq:rate} after summing over ranks. Since
$|\mathcal K_L|=1+\lceil\log_2 L\rceil$, the mixture retains the
optimal logarithmic rate. For $L=64$, optimizing just seven
mixing probabilities increases the worst-case variance coefficient
by less than $0.011\%$ relative to optimizing all 64 rank
probabilities. Appendix~\ref{app:cert} gives the mixing probabilities
and verifies this guarantee using a dual lower bound on $C_{64}$.

Algorithm~\ref{alg:dyadic} summarizes the full procedure
under a fixed tie order. To average over ties, replace
steps 5--7 by drawing a candidate directly from the
tie-averaged verification distribution, and use the
tie-averaged winning and verification probabilities in
step 10 (Appendix~\ref{app:ties}).

\ifcsname c@algorithm\endcsname\else
  \newcounter{algorithm}
\fi
\begin{table}[t]
\refstepcounter{algorithm}\label{alg:dyadic}
\centering
\small
\renewcommand{\arraystretch}{1.12}
\setlength{\tabcolsep}{0pt}
\begin{tabular*}{\columnwidth}{@{}r@{\hspace{.8em}}l@{\extracolsep{\fill}}l@{}}
\toprule
\multicolumn{3}{@{}l}{\normalsize\textbf{Algorithm~\thealgorithm}\quad Dyadic active verification}\\
\midrule
\multicolumn{3}{@{}l}{\makebox[3.8em][l]{\textbf{Input}} $m$ questions with $L$ ranked responses each.}\\
\multicolumn{3}{@{}l}{\makebox[3.8em][l]{\textbf{Output}} Accuracy estimates for all $L$ budgets.}\\
\addlinespace[.4em]
\multicolumn{3}{@{}l}{\textit{Compute once per pool size}}\\
1 & Compute $W_{n,r}$ for all $n,r$ using Eq.~\eqref{eq:winner}. &\\
2 & Solve Eq.~\eqref{eq:mix} for the mixing weights $p$. &\\
3 & Set $q_r \gets \sum_{k\in\mathcal K_L}p_k W_{k,r}$ for each rank $r$. &\\
\addlinespace[.4em]
\multicolumn{3}{@{}l}{\textit{Verify one response per question}}\\
4 & \textbf{for} $i=1,\ldots,m$ \textbf{do} &\\
5 & \quad Draw $k_i\sim p$. &\\
6 & \quad Draw a uniform subset $S_i$ of $k_i$ ranks &\\
  & \quad from $\{1,\ldots,L\}$. &\\
7 & \quad Set $R_i\gets\min S_i$ and observe $Y_{i,R_i}$. &\\
8 & \textbf{end for} &\\
\addlinespace[.4em]
\multicolumn{3}{@{}l}{\textit{Estimate the accuracy curve}}\\
9 & Use a fixed predictor $h$ (default $1/2$) or &\\
  & cross-fit $h$ across questions. &\\
10 & \textbf{return} $\{\widehat V_n^{\mathrm{DR}}\}_{n=1}^L$ using Eq.~\eqref{eq:dr}. &\\
\bottomrule
\end{tabular*}
\end{table}

\section{Experiments}
\label{sec:experiments}

The minimax result in Section~\ref{sec:design} concerns
binary labels in a rank-only population model. On fixed
pools, calibration can make some ranks easier to predict
than others, so the design minimizing the worst-case
variance coefficient need not minimize the observed RMSE.
We examine how much precision active verification gains
over uniform sampling at the same labeling cost and how
closely a tuned dyadic mixture matches full-rank
optimization after calibration.

\subsection{Estimating the Best-of-$N$ curve}
\label{sec:setup}
\label{sec:main-comparison}

Our main experiment uses 500 MATH questions
\citep{hendrycks2021math}. For each question, a process
reward model (PRM) and an outcome reward model (ORM)
separately rank the same 64 responses from PRM800K
\citep{lightman2024}.

For each scorer, we reserve 100 questions for calibration,
verify one uniformly drawn response per question, and fit
a spline logistic regression to predict correctness from
the reward score \citep{schweisthal2026}. All eight
verification rules share this predictor and verify one
response on each of the remaining 400 questions, reusing
those 400 labels at all 64 budgets (Eq.~\eqref{eq:dr}).
We average winning and verification probabilities
separately within ties.

The baselines include uniform sampling, inverse-rank
sampling ($q_r\propto 1/r$), and an envelope rule
($q_r\propto\max_n W_{n,r}$) motivated by variance bounds
for evaluating multiple policies \citep{tucker2023}.

To examine the role of intermediate subset sizes, we
compare endpoint mixtures, which allow only $k=1,64$,
with dyadic mixtures, which also allow
$k=2,4,8,16,32$. Each family uses either equal weights
or mixing probabilities optimized before labeling via
Eq.~\eqref{eq:mix} restricted to the allowed sizes.
Full-rank minimax optimizes all 64 rank probabilities
directly.

The reference curve $V_n$ uses all $400\times64$
evaluation labels in each split. For each of five splits
and 16 draws of the calibration labels per split,
Eq.~\eqref{eq:variance} gives the exact conditional mean
squared error over verification draws. At each budget,
we average these 80 values and take the square root.
We report the largest root mean squared error (RMSE)
across budgets (Appendix~\ref{app:fixed}).

\begin{table}[t]
\centering
\small
\begin{tabular*}{\columnwidth}
{@{\extracolsep{\fill}}lcc@{}}
\toprule
Verification rule & PRM & ORM \\
\midrule
Uniform (BoN-DR) & 13.60 (64) & 14.53 (64) \\
Inverse rank     & 3.32 (64)  & 3.54 (64)  \\
Envelope         & 2.35 (64)  & 2.51 (64)  \\
\midrule
Equal endpoint   & 5.74 (25)  & 6.21 (25)  \\
Tuned endpoint   & 4.60 (29)  & 4.97 (29)  \\
Equal dyadic     & 2.72 (64)  & 2.91 (64)  \\
Tuned dyadic     & 2.30 (3)   & 2.38 (5)   \\
\midrule
Full-rank minimax & 2.30 (3)  & 2.38 (5)   \\
\bottomrule
\end{tabular*}
\caption{Maximum RMSE on MATH in percentage points,
with the corresponding generation budget in parentheses.}
\label{tab:main}
\end{table}

\begin{figure}[t]
  \centering
  \includegraphics[width=\columnwidth]{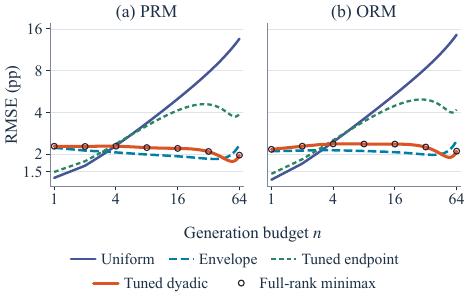}
  \caption{RMSE in percentage points on MATH.
  Both axes use logarithmic scales. Open circles show
  full-rank minimax at selected budgets.}
  \label{fig:curves}
\end{figure}

\paragraph{Estimation precision.}
Relative to uniform verification, tuned dyadic sampling
reduces maximum RMSE by 83.1\% for PRM and 83.6\% for ORM
(Table~\ref{tab:main}). With seven mixing weights, it
matches full-rank minimax to two decimal places for
both scorers. Relative to envelope sampling, the
reductions are 2.4\% and 5.2\%, respectively.

The gains persist with fewer labels. We repeat the
comparison with 50, 100, 200, and 400 labeled questions,
using one fifth for calibration and the rest for
evaluation. The reference curve changes with the
evaluation set. Across all five labeling budgets and
both scorers, tuned dyadic sampling reduces maximum RMSE
by 82.8\%--84.0\% relative to uniform verification and
stays within 0.002 percentage points of full-rank
minimax. Its maximum RMSE is also lower than that of
envelope sampling in all ten settings
(Appendix~\ref{app:fixed}).

\begin{table*}[t]
\centering
\small
\setlength{\tabcolsep}{3pt}
\begin{tabular*}{\textwidth}
{@{\extracolsep{\fill}}lccccccc@{}}
\toprule
Dataset and setting & $L$ & Uniform & Inverse rank &
Envelope & Equal dyadic & Tuned dyadic & Full-rank \\
\midrule
MATH, PRM (resampled)
& 8   & 3.97  & 1.96 & 1.71 & 1.88 & 1.85 & 1.85 \\
& 16  & 5.73  & 2.28 & 1.92 & 2.12 & 2.01 & 2.00 \\
& 32  & 8.27  & 2.58 & 2.05 & 2.32 & 2.12 & 2.13 \\
& 64  & 11.70 & 2.89 & 2.17 & 2.51 & 2.22 & 2.22 \\
& 128 & 16.40 & 3.11 & 2.26 & 2.74 & 2.31 & 2.31 \\
\addlinespace
MATH, ORM (resampled)
& 8   & 4.23  & 2.07 & 1.67 & 1.70 & 1.76 & 1.76 \\
& 16  & 6.41  & 2.53 & 1.91 & 2.05 & 1.92 & 1.92 \\
& 32  & 9.41  & 2.95 & 2.12 & 2.39 & 2.04 & 2.05 \\
& 64  & 13.70 & 3.33 & 2.35 & 2.73 & 2.18 & 2.18 \\
& 128 & 20.29 & 3.70 & 2.56 & 3.03 & 2.29 & 2.29 \\
\addlinespace
AceMath (median)
& 64 & 10.02 & 2.32 & 1.91 & 2.21 & 1.95 & 1.96 \\
H4, Llama-3.2-1B
& 64 & 24.48 & 4.97 & 3.55 & 4.22 & 3.42 & 3.43 \\
H4, Llama-3.2-3B
& 64 & 22.09 & 4.91 & 3.51 & 4.07 & 3.34 & 3.35 \\
\addlinespace
SummEval, BARTScore-CNN
& 16 & 8.26 & 2.62 & 2.59 & 2.95 & 2.73 & 2.71 \\
SummEval, PRISM
& 16 & 7.42 & 2.56 & 2.64 & 3.03 & 2.73 & 2.73 \\
SummEval, ROUGE-2 F
& 16 & 8.64 & 2.83 & 2.52 & 2.89 & 2.65 & 2.63 \\
\bottomrule
\end{tabular*}
\caption{Maximum per-budget RMSE in accuracy percentage
points for math and rating points (0--100) for SummEval.
MATH reports the mean of the maxima over 16 resampled
pools with two-fold cross-fitting. AceMath reports
medians over 14 benchmark--scorer pairs. Full-rank
denotes full-rank minimax.}
\label{tab:external}
\end{table*}

\paragraph{Intermediate subset sizes.}
The tuned endpoint mixture draws uniformly with
probability 0.854 and otherwise verifies the top
response. For both scorers, its largest error occurs
at an intermediate budget, $n=29$. At this budget,
tuned dyadic sampling lowers PRM RMSE from 4.60 to
2.13 percentage points. Over the full budget range,
it reduces maximum RMSE by 50.0\% for PRM and 52.0\%
for ORM relative to the tuned endpoint mixture.
Even equal dyadic weights yield lower maximum RMSE
than the tuned endpoint mixture.

\paragraph{Trade-offs across budgets.}
\label{sec:budget-curves}
Figure~\ref{fig:curves} shows how the gains vary across
budgets. For Best-of-1, every response is equally likely
to win. Switching from uniform to tuned dyadic sampling
raises PRM RMSE from 1.36 to 2.29 percentage points at
this budget, but lowers it from 13.60 to 1.98 points
at $n=64$. For both scorers, uniform sampling is more
precise at budgets 1--3 and tuned dyadic sampling at
budgets 4--64.

Envelope sampling achieves lower RMSE than tuned dyadic
sampling at budgets 1--44 for PRM and 1--45 for ORM,
but its error peaks at $n=64$ for both scorers.
Tuned dyadic sampling trades some precision at smaller
budgets for a lower maximum error across the curve.
Figure~\ref{fig:all-curves} in Appendix~\ref{app:fixed}
shows all eight verification rules.

\subsection{Across pool sizes and tasks}
\label{sec:external}

\paragraph{Candidate pool sizes.}
We draw 16 sets of nested pools from the full PRM800K
archive, sampling 8, 16, 32, 64, and 128 responses per
question without replacement, with ties following draw
order. To use all questions for evaluation without reserving
a separate calibration set, we use two-fold cross-fitting.
For mathematical reasoning, the predictor groups responses
by both score and rank. For summarization, it uses rank
groups alone. Since each fold trains
the predictor for the other, estimation errors can be
correlated across folds. For each pool, we therefore
estimate RMSE over 1,024 label draws, refitting the
predictor each time, and average the resulting per-pool
maxima (Appendix~\ref{app:resampling}).

As the pool grows from 8 to 128 responses, the average
maximum RMSE for PRM rises from 3.97 to 16.40 percentage
points under uniform verification, compared with 1.85
to 2.31 points under tuned dyadic sampling
(Table~\ref{tab:external}). At $L=128$, the corresponding
errors for ORM are 20.29 and 2.29 points. At all five
pool sizes, the averages for tuned dyadic sampling and
full-rank minimax differ by less than 0.012 percentage
points for both scorers.

\paragraph{External benchmarks.}
We evaluate two additional mathematical reasoning
collections with $L=64$: AceMath-RewardBench, where each
pool combines eight responses from each of eight
generators \citep{liu2025}, and H4 MATH-500 pools of 64
responses from a single generator \citep{beeching2024}.
Both use 1,024 labeling trials with two-fold
cross-fitting by question. Across
the 14 AceMath benchmark--scorer pairs and both H4
generators, the maximum RMSEs of tuned dyadic sampling
and full-rank minimax differ by at most 0.03 percentage
points.

To evaluate performance with human judgments, we use
three automatic scorers to rank 16 summaries for each
of 100 news articles from SummEval \citep{fabbri2021}.
For each ranking, the verification rule selects one
summary per article. We draw one of its three expert
raters uniformly and rescale the mean of that expert's
four ratings to 0--100. Each of 4,096 trials uses
100 rating forms and cross-fits predictions by article.
The reference curve uses all 4,800 forms
(Appendix~\ref{app:cross}).

On SummEval, maximum RMSE ranges from 7.42 to 8.64
rating points under uniform verification and from
2.65 to 2.73 under tuned dyadic sampling. The gap
to full-rank minimax is at most 0.02 points for
each scorer.

The relative performance of active verification rules
also depends on calibration. Envelope sampling achieves lower maximum RMSE than
tuned dyadic sampling on average across resampled
PRM pools and for all three summarization scorers. In a separate comparison on the same PRM pools
at $L=64$, we hold the calibration labels and evaluation
questions fixed. Tuned dyadic sampling performs better
with spline calibration, whereas envelope sampling
performs better with score-and-rank binning
(Appendix~\ref{app:calibration-effect}).

\paragraph{Additional experiments.}
Appendix~\ref{app:residual-design} examines whether
calibration labels can improve verification design.
Appendices~\ref{app:expert} and~\ref{app:ties}
analyze expert disagreement and tied scores.
Appendix~\ref{app:decisions} covers deployment
decisions, including budget selection and comparisons
between scorers.

\section{Conclusion}
\label{sec:conclusion}

The cost of evaluating Best-of-$N$ across generation
budgets depends on how much their winning-rank
distributions overlap. A single verified response can
inform many budgets, and the ranking reveals how often
that response would be selected at each budget before
any labels are collected. Exploiting this overlap allows
us to maintain a given worst-case estimation precision
with only logarithmic growth in the number of labels
under our rank-only model.

\section*{Limitations}

Our method assumes that candidate responses and their proxy rankings are available before verification. It is most useful when verifying responses is costly relative to generating and scoring them. We focus on allocating one correctness label per question to estimate performance across generation budgets.

The minimax guarantee concerns unbiased estimation in a rank-only model. Additional information, such as candidate content or score magnitudes, may support more efficient task-specific designs. Our experiments incorporate score-based calibration and examine robustness across candidate-pool draws, tasks, and scorers, while our main sampling rules remain label-independent.

The design minimizes the largest per-budget variance coefficient. As our experiments illustrate, the best allocation for a particular budget or deployment decision can differ from the allocation for the full curve. Extending the framework to multiple labels per question and incorporating specific decision objectives into verification design are natural directions for future work.

\section*{AI Use Disclosure}

We used large language models as an assistive tool during
several stages of preparing this work: deriving the proof of
Theorem~\ref{thm:log}, assisting in creating
Figure~\ref{fig:verification-mechanism}, conducting a
paragraph-by-paragraph language and clarity check of the
manuscript, reviewing our experimental code, and generating
a round of simulated peer-review feedback whose suggestions
we consulted during revision. The authors independently
checked every mathematical derivation, verified all code and
experimental results, decided which revisions to adopt, and
take full responsibility for the entire paper.
\bibliography{references}

\clearpage
\clearpage
\appendix
\numberwithin{equation}{section}
\counterwithin{table}{section}

\section{Optimal rank sampling}
\label{app:optimal}

\subsection{Fixed-pool variance}

Each question has $L$ candidates, and rank $1$ has the highest proxy score. At budget $n$, rank $r$ wins precisely when it is selected together with $n-1$ of the $L-r$ lower-ranked candidates. Hence $W_{n,r}=\binom{L-r}{n-1}/\binom{L}{n}$ and $\sum_r W_{n,r}=1$. These are the rank weights used to evaluate a fully labeled pool \citep{nakano2021}.

Fix the candidates, labels, and predictions for question $i$, and write $e_{i,r}=Y_{i,r}-h_{i,r}$. Draw $R_i\sim q$ with $q_r>0$ at every rank. Only the residual correction $Z_{i,n}=W_{n,R_i}e_{i,R_i}/q_{R_i}$ in Eq.~\eqref{eq:dr} depends on the sampled rank. Summing over possible draws gives
\begin{equation}
\label{eq:app-residual-moments}
\begin{aligned}
 \mathbb E[Z_{i,n}] &= \sum_r W_{n,r} e_{i,r},\\
 \mathbb E[Z_{i,n}^2] &= \sum_r \frac{W_{n,r}^2 e_{i,r}^2}{q_r}.
\end{aligned}
\end{equation}
Adding the prediction for the full pool $\sum_r W_{n,r}h_{i,r}$ to the first moment recovers the question's true accuracy $\sum_r W_{n,r}Y_{i,r}$. The resulting estimator is unbiased for any fixed predictions. Subtracting the squared first moment from the second, summing over the $m$ independent draws, and dividing by $m^2$ gives Eq.~\eqref{eq:variance}. With $h_{i,r}=1/2$, binary labels give $e_{i,r}^2=1/4$ and ratings in $[0,1]$ satisfy $e_{i,r}^2\le 1/4$. Dropping the squared mean yields Eq.~\eqref{eq:bound}.

For unbiasedness, it suffices that each question's predictions be independent of its verification draw. They may therefore be fitted using labels from other folds. When all predictions are fixed before the independent draws, the conditional variances add directly. Our main experiment uses separate calibration questions, so its conditional variance can be computed exactly. In the two-fold cross-fitting experiments, we refit the predictor on each labeling trial and compute RMSE from the resulting estimation errors.

\subsection{Dual representation}

Write $f_n(q)=\sum_r W_{n,r}^2/q_r$. Equation~\eqref{eq:design} minimizes a scalar $t$ subject to $q\in\Delta_L$ and $f_n(q)\le t$ at every budget. Since $f_1(q)=L^{-2}\sum_r 1/q_r$, every nonempty finite sublevel set $C(q)\le B$ satisfies $q_r\ge 1/(BL^2)$ for all $r$. Such a set is compact, so the continuous objective attains its minimum in the simplex interior. Uniform $q$ and any $t>\max_n f_n(q)$ are strictly feasible, so strong duality holds and the dual maximum is attained for this convex problem.

Assign a multiplier $\lambda_n\ge0$ to each budget constraint. The infimum over $t$ is finite only if $\sum_n\lambda_n=1$. With $a_r=(\sum_n\lambda_n W_{n,r}^2)^{1/2}$, the remaining objective at fixed $\lambda$ is $\sum_r a_r^2/q_r$. Cauchy--Schwarz gives
\begin{equation}
\label{eq:app-dual-cs}
\begin{aligned}
 \left(\sum_r a_r\right)^2
 &=\left(\sum_r\frac{a_r}{\sqrt{q_r}}\sqrt{q_r}\right)^2
 \le \sum_r\frac{a_r^2}{q_r}.
\end{aligned}
\end{equation}
The infimum corresponds to $q_r$ proportional to $a_r$. If some $a_r=0$, strictly positive probability vectors can approach this allocation arbitrarily closely. Maximizing over $\lambda\in\Delta_L$ gives the dual value in Eq.~\eqref{eq:dual}. At a primal--dual optimum, stationarity in $q_r$ makes $a_r^2/(q_r^\star)^2$ constant over ranks. At least one $a_r$ is positive and all $q_r^\star$ are positive, so the constant is positive. In particular, $a_L^2=\lambda_1^\star/L^2>0$ because rank $L$ wins only at budget one. Normalizing gives $q_r^\star=a_r/\sum_s a_s$. Complementary slackness gives $\lambda_n^\star[f_n(q^\star)-C_L]=0$. Thus only budgets attaining the largest variance coefficient can receive positive dual weight.

For $L=4$, take $\lambda_1=2/5$, $\lambda_4=3/5$, and all other weights zero. Equation~\eqref{eq:dual} gives $q=(5,1,1,1)/8$. In budget order, the four coefficients are $8/5$, $68/45$, $7/5$, and $8/5$. The dual weights are supported on the two endpoints where the maximum is attained. This pair $(q,\lambda)$ therefore certifies matching upper and lower bounds of $8/5$.

\subsection{Adaptive lower bound}
\label{app:adaptive}

In Theorem~\ref{thm:minimax}, the variance also accounts for random sampling of questions and candidate pools. Let $\theta_r$ be the population probability of correctness at rank $r$ and $\mu_n=\sum_r W_{n,r}\theta_r$. We compute the variance at each budget and take the largest value, $\max_n\operatorname{Var}(\widehat\mu_n)$.

\paragraph{Attainment.}
On a fresh question, draw $R$ independently from a fixed distribution $q$ and observe $Y_R$. The midpoint estimator $G_n=1/2+(W_{n,R}/q_R)(Y_R-1/2)$ has expectation $\mu_n$. The squared residual of every binary label is $1/4$, so for $\widehat\mu_n=m^{-1}\sum_i G_{i,n}$ with independent copies $G_{i,n}$ we obtain
\begin{equation}
\label{eq:app-pop-variance}
\begin{aligned}
 \operatorname{Var}_\theta(\widehat\mu_n)
 =\frac1m\left[
 \frac14\sum_r\frac{W_{n,r}^2}{q_r}
 -\left(\mu_n-\frac12\right)^2\right].
\end{aligned}
\end{equation}
Taking $q=q^\star$ bounds the variance by $C_L/(4m)$ at every budget. At $\theta_0=(1/2,\ldots,1/2)$, the squared mean term vanishes at all budgets simultaneously, so the worst budget attains the bound.

\paragraph{Lower bound.}
Fix any rank-query strategy. On question $i$, it may use previous ranks, previous labels, and independent randomness to select $R_i$, then observe $Y_i=Y_{i,R_i}$. For the lower bound, consider independent questions whose within-question labels are also independent, with a Bernoulli label of mean $\theta_r$ at rank $r$. Any estimator unbiased throughout the population model must also be unbiased in this submodel.

Write $N_r=\sum_{i=1}^m\mathbf{1}\{R_i=r\}$. Conditional on the observed history, the sampling rule does not depend on the parameter. Only the conditional label probabilities therefore contribute to the likelihood derivative. For $g\in\mathbb R^L$, differentiating the joint log likelihood along $\theta_0+ug$ at $u=0$ gives a score $S_g$ satisfying
\begin{equation}
\label{eq:app-score}
\begin{aligned}
 S_g &= 4\sum_{i=1}^m g_{R_i}(Y_i-1/2),\\
 \mathbb E_0 S_g &=0,\qquad
 \mathbb E_0 S_g^2=4\sum_r g_r^2\,\mathbb E_0N_r .
\end{aligned}
\end{equation}
Each increment has mean zero conditional on the history and the current rank, so cross terms at distinct times have expectation zero. Let $T_n$ be an estimator unbiased for every $\theta$. Differentiating $\mathbb E_\theta T_n=\sum_r W_{n,r}\theta_r$ in the same direction gives $\mathbb E_0[(T_n-1/2)S_g]=\sum_r W_{n,r}g_r$. It suffices to consider estimators of finite variance. We include the strategy's random seeds in the observation. Their distribution is independent of the parameter and cancels in the likelihood ratio. What remains is a product of Bernoulli likelihood ratios indexed by the finite history of ranks and labels. For fixed $g$, this product and its derivative are uniformly bounded near $u=0$. A constant times $|T_n|$ thus dominates the differentiated integrand, justifying the exchange by dominated convergence.

Set $\bar q_r=\mathbb E_0N_r/m$. If $\bar q_r=0$ at some rank, take $g$ supported on that rank, with $g_r=1$. The score in Eq.~\eqref{eq:app-score} vanishes almost surely, yet $W_{1,r}=1/L>0$, contradicting unbiasedness at budget $1$. Thus all $\bar q_r$ are positive. Choosing $g_r=W_{n,r}/\bar q_r$ and applying Cauchy--Schwarz to the score covariance gives
\begin{equation}
\label{eq:app-info-bound}
 \operatorname{Var}_0(T_n)\ge\frac{1}{4m}
 \sum_r\frac{W_{n,r}^2}{\bar q_r}.
\end{equation}
Every budget shares the same vector $\bar q$, with $\sum_r\bar q_r=1$. Maximizing the lower bound in Eq.~\eqref{eq:app-info-bound} over budgets gives $\max_n\operatorname{Var}_0(T_n)\ge C(\bar q)/(4m)\ge C_L/(4m)$. Together with Eq.~\eqref{eq:app-pop-variance}, this proves Theorem~\ref{thm:minimax}. For uniform verification, $\bar q_r=1/L$ and only the top rank has positive winning probability at $n=L$. The two bounds then agree at $L/(4m)$.

The distinction between fixed-pool and population variance matters for this last constant. Conditional on \emph{fixed} questions and binary labels, the midpoint estimator under uniform verification has variance $(L-1)/(4m)$ at $n=L$ by Eq.~\eqref{eq:variance}. Resampling questions and pools under $\theta_0$ contributes a further $1/(4m)$ from the variance of the sample mean of the top-ranked labels. The two terms sum to the population variance $L/(4m)$ in Theorem~\ref{thm:minimax}.

\section{Sharp logarithmic scaling}
\label{app:log}

Let $H_L=\sum_{r=1}^L 1/r$. To prove Theorem~\ref{thm:log}, we first derive the constant $1/4$ from the winning probabilities. We then use the symmetry between ranks and budgets to construct a verification distribution for the upper bound and a distribution over budgets for the lower bound. Both bounds on $C_L$ have the same leading term.

\subsection{Winning probabilities}

Set $P_{n,r}=LW_{n,r}/n$. Rank $r$ is included with probability $n/L$, so $P_{n,r}$ is the conditional probability that the other $n-1$ candidates all rank below it. For $n+r\le L+1$, Eq.~\eqref{eq:winner} gives
\begin{equation}
\label{eq:app-kernel-product}
\begin{aligned}
 P_{n,r}
 &=\frac{(L-r)!\,(L-n)!}{(L-1)!\,(L-n-r+1)!}\\
 &=\prod_{j=0}^{n-2}\left(1-\frac{r-1}{L-1-j}\right).
\end{aligned}
\end{equation}
The empty product is $1$, and $P_{n,r}=0$ when $n+r>L+1$. The factorial expression gives the symmetry $P_{n,r}=P_{r,n}$. Applying $1-u\le e^{-u}$ to each factor gives, for all $n,r$ and $L\ge2$,
\begin{equation}
\label{eq:app-kernel-tail}
 0\le P_{n,r}\le
 \exp\!\left(-\frac{(n-1)(r-1)}{L-1}\right).
\end{equation}

Let $n\to\infty$ with $a=n/L\to0$ and consider ranks with $ar\in[0,M]$. Since $r/L\le M/n$, all these ranks eventually lie in the support of Eq.~\eqref{eq:app-kernel-product}. Write $u_j=(r-1)/(L-1-j)$. The denominators satisfy $L-1-j=L(1+O(a))$, so uniformly on this interval,
\[
\begin{aligned}
 \max_j u_j &= O_M(1/n),\\
 \sum_j u_j &= ar+O_M(a+1/n),\\
 \sum_j u_j^2 &= O_M(1/n).
\end{aligned}
\]
Expanding $\log(1-u_j)$ gives $P_{n,r}=e^{-ar}+o(1)$ uniformly for $ar\le M$. Define $T_L(n)=\sum_{r=1}^L rW_{n,r}^2$. Since $W_{n,r}=aP_{n,r}$,
\begin{equation}
\label{eq:app-kernel-limit}
\begin{aligned}
 T_L(n)&=a\sum_{r=1}^L(ar)P_{n,r}^2\\
 &\longrightarrow \int_0^\infty xe^{-2x}\,dx=\frac14 .
\end{aligned}
\end{equation}
On $ar\le M$, the uniform approximation above gives a Riemann sum with step $a$. For $ar>M\ge2$ and $n\ge2$, Eq.~\eqref{eq:app-kernel-tail} gives $P_{n,r}^2\le e^a e^{-ar}\le e e^{-ar}$. Since $xe^{-x}$ decreases on $[1,\infty)$, each tail term is at most $e\int_{a(r-1)}^{ar} xe^{-x}\,dx$. The intervals start above $M-1$, so the tail is bounded by $e\int_{M-1}^\infty xe^{-x}\,dx$, which vanishes uniformly as $M\to\infty$.

The upper bound sums over ranks for a given budget, whereas the lower bound sums over budgets for a given rank. The symmetry in Eq.~\eqref{eq:app-kernel-product} relates the two. Substituting $W_{n,r}=(n/L)P_{n,r}$ gives, for every $r$,
\begin{equation}
\label{eq:app-kernel-symmetry}
 r^2\sum_{n=1}^L\frac{W_{n,r}^2}{n}
 =\sum_{n=1}^L nW_{r,n}^2=T_L(r).
\end{equation}

\subsection{Upper bound}

Take $K=\max\{2,\lfloor\sqrt{\log L}\rfloor\}$ and let $I_L=\{j:K<j<L/K\}$. Equation~\eqref{eq:app-kernel-limit} holds along every sequence with $n\to\infty$ and $n/L\to0$, so
\begin{equation}
\label{eq:app-kernel-uniform}
 \sup_{j\in I_L}|T_L(j)-1/4|\longrightarrow 0.
\end{equation}
Otherwise, some sequence of indices in $I_L$ would have error bounded away from zero. Those indices tend to infinity and their ratios to $L$ vanish, contradicting Eq.~\eqref{eq:app-kernel-limit}.

For interior budgets, the unnormalized weights $1/r$ already give the desired leading constant by Eq.~\eqref{eq:app-kernel-uniform}. To cover the endpoints, let $E_L=\{1,\ldots,L\}\setminus I_L$ and $b_r=\max_{n\in E_L}W_{n,r}$. At the low end, $\sum_r\max_{n\le K}W_{n,r}\le\sum_{n\le K}\sum_r W_{n,r}=K$. For $n\ge L/K$ and $L\ge2K$, Eq.~\eqref{eq:app-kernel-tail} gives $W_{n,r}\le e^{-(r-1)/(2K)}$. Summing this bound over ranks gives $(1-e^{-1/(2K)})^{-1}\le1+2K$. Consequently $\sum_r b_r=O(K)$. The extra mass needed to cover the endpoints is therefore negligible relative to the harmonic sum.

Set $v_r=1/r+4b_r$ and $q_r=v_r/Z_L$, where $Z_L=\sum_r v_r=H_L+O(K)=(1+o(1))\log L$. For $n\in E_L$, the inequality $v_r\ge4W_{n,r}$ gives
\[
 \sum_r\frac{W_{n,r}^2}{q_r}
 \le\frac{Z_L}{4}\sum_r W_{n,r}=\frac{Z_L}{4}.
\]
For $n\in I_L$, using $v_r\ge1/r$ and Eq.~\eqref{eq:app-kernel-uniform} bounds the same coefficient by $Z_LT_L(n)\le Z_L(1/4+o(1))$ uniformly in $n$. Substituting this feasible design into Eq.~\eqref{eq:design} gives $\limsup_{L\to\infty}C_L/\log L\le1/4$.

\subsection{Matching lower bound}

To exploit the symmetry between ranks and budgets, we choose harmonic weights $\lambda_n=1/(nH_L)$ in Eq.~\eqref{eq:dual}. This feasible distribution over budgets gives a lower bound on $C_L$. By Eq.~\eqref{eq:app-kernel-symmetry},
\begin{equation}
\label{eq:app-log-dual}
\begin{aligned}
 C_L&\ge
 \left(\sum_{r=1}^L\sqrt{\sum_{n=1}^L\lambda_nW_{n,r}^2}\right)^2\\
 &=\frac{1}{H_L}
 \left(\sum_{r=1}^L\frac{\sqrt{T_L(r)}}{r}\right)^2 .
\end{aligned}
\end{equation}
All summands are nonnegative, so we can restrict the sum to $r\in I_L$. On this range $\sqrt{T_L(r)}=1/2+o(1)$ uniformly by Eq.~\eqref{eq:app-kernel-uniform}, and $\sum_{r\in I_L}1/r=H_L-O(1+\log K)=(1+o(1))H_L$. Equation~\eqref{eq:app-log-dual} therefore gives $\liminf_{L\to\infty} C_L/\log L\ge1/4$. Combining the bounds and substituting into the exact variance $C_L/(4m)$ from Theorem~\ref{thm:minimax} proves Eq.~\eqref{eq:log}.

\section{Dyadic sampling guarantees}
\label{app:dyadic}

\subsection{Bound for all pool sizes}

We prove Proposition~\ref{prop:dyadic}. Let $J=|\mathcal K_L|=1+\lceil\log_2 L\rceil$. There are $\lceil\log_2 L\rceil$ powers of two strictly below $L$, and we include $L$ once. For rank $r$ to win in a subset of size $n$, it must first be included, which occurs with probability $n/L$. The other $n-1$ responses must then come from the $L-r$ lower-ranked candidates. Hence
\[
 W_{n,r}=\frac{n}{L}\,
 \frac{\binom{L-r}{n-1}}{\binom{L-1}{n-1}}.
\]
At fixed $r$, the second factor is nonincreasing in $n$. To see this, randomly permute the other $L-1$ candidates. If the first $n-1$ candidates all rank below $r$, so do the first $k-1$ for any $k\le n$. For each $n$, choose the largest power of two $k\le n$. Then $W_{n,r}\le(n/k)W_{k,r}\le 2W_{k,r}$. Choosing uniformly among the $J$ subset sizes gives $q_r\ge W_{k,r}/J$. Thus $W_{n,r}\le 2Jq_r$, and
\[
 \sum_{r=1}^L\frac{W_{n,r}^2}{q_r}
 \le 2J\sum_{r=1}^L W_{n,r}=2J.
\]
Equal weights satisfy this bound at every budget, so the optimized mixture does as well. Every mixture with finite objective induces a feasible rank distribution. It follows that $C_L\le C_L^{\mathrm{mix}}\le 2J$. Together with Theorem~\ref{thm:log}, this gives $C_L^{\mathrm{mix}}=\Theta(\log L)$.

To compute the winning probabilities, we initialize each row with $W_{n,1}=n/L$ and use the recursion
\[
 W_{n,r+1}=W_{n,r}\frac{L-r-n+1}{L-r}
\]
up to the last positive entry at rank $L-n+1$. We set all subsequent entries to zero. To solve Eq.~\eqref{eq:mix}, we minimize a scalar $t$ over the mixing weights on the probability simplex, subject to $\sum_r W_{n,r}^2/q_r(p)\le t$ for every deployment budget $n$. The calculation uses only the pool size and the winning probabilities. The resulting sampling probabilities can be reused for every question with that pool size.

\paragraph{Numerical optimization.}
For both the unrestricted dual in Eq.~\eqref{eq:dual} and the
mixture problem in Eq.~\eqref{eq:mix}, we use SciPy's SLSQP
with analytic gradients, uniform initial weights, and
\texttt{ftol} set to $10^{-13}$. We allow up to 1,500 iterations
for the dual and 500 for the mixture. For the mixture, we initialize
$t=20$ and impose $p_1\ge 10^{-7}$ to keep all denominators
positive during optimization. For the unrestricted design, we compare the objective at the
feasible solution with the dual lower bound.
For the mixture, we obtain a lower bound by solving a linear
program over the supporting hyperplanes of the budget coefficients
at the computed weights. The rational certificate below verifies
the comparison at $L=64$ independently of solver tolerances.

\subsection{Certificate for 64 candidates}
\label{app:cert}

Table~\ref{tab:certweights} gives a feasible mixture $p$ for Eq.~\eqref{eq:mix}. For the dual bound, assign budgets $1,6,18,64$ respective weights proportional to
\[
 \begin{gathered}
2898692185,\quad 1381767499,\\
1561621766,\quad 4157918550
\end{gathered}
\]
and all others zero. These integers sum to $10^{10}$.

\begin{table}[t]
\centering
\small
\begin{tabular*}{\columnwidth}{@{\extracolsep{\fill}}ccc@{}}
\toprule
Size $k$ & Experiment & $10^{10}p_k$ \\
\midrule
1  & 0.350718868            & 3507188675 \\
2  & $1.61\times 10^{-16}$  & 0 \\
4  & 0.004082806            & 40828055 \\
8  & 0.110666617            & 1106666169 \\
16 & 0.119882625            & 1198826254 \\
32 & 0.069611304            & 696113039 \\
64 & 0.345037781            & 3450377808 \\
\bottomrule
\end{tabular*}
\caption{Probabilities of drawing each subset size. The experimental probabilities are rounded. The last column gives exact numerators with a common denominator of $10^{10}$. The corresponding probabilities sum to one.}
\label{tab:certweights}
\end{table}

We compute the upper bound $U=C(q(p))$ using exact rational arithmetic. We round each $a_r(\lambda)$ down to a multiple of $10^{-14}$ and square the sum of the rounded values to obtain the lower bound $D$. Equations~\eqref{eq:design} and~\eqref{eq:dual} give
\[
  \begin{aligned}2.3286703 < D &\le C_{64} \le C_{64}^{\mathrm{mix}}
  \\ &\le U < 2.3289255.\end{aligned}
\]
Thus $U/D-1<0.011\%$. This bounds the relative increase in the midpoint variance coefficient. Calibrated RMSE also depends on the realized residuals.

\section{Fixed and resampled pools}
\label{app:pools}

\subsection{Fixed-pool evaluation}
\label{app:fixed}

\begin{table*}[t]
\centering
\small
\setlength{\tabcolsep}{3pt}
\begin{tabular*}{\textwidth}
{@{\extracolsep{\fill}}lrrrrrrrrr@{}}
\toprule
& & & & &
\multicolumn{2}{c}{Endpoint} &
\multicolumn{2}{c}{Dyadic} & \\
\cmidrule(lr){6-7}\cmidrule(lr){8-9}
Scorer & $n$ & Uniform & Inverse rank & Envelope &
Equal & Tuned & Equal & Tuned & Full-rank \\
\midrule
PRM & 1  & 1.356  & 2.289 & 2.234 & 2.091 & 1.497
    & 2.577 & 2.291 & 2.291 \\
    & 8  & 3.364  & 1.613 & 1.998 & 4.266 & 3.215
    & 1.659 & 2.239 & 2.240 \\
    & 29 & 7.288  & 1.960 & 1.870 & 5.675 & 4.597
    & 1.831 & 2.129 & 2.136 \\
    & 64 & 13.601 & 3.316 & 2.353 & 1.687 & 3.930
    & 2.724 & 1.975 & 1.975 \\
\addlinespace
ORM & 1  & 1.315  & 2.119 & 2.110 & 2.031 & 1.450
    & 2.374 & 2.175 & 2.176 \\
    & 8  & 3.609  & 1.699 & 2.116 & 4.591 & 3.455
    & 1.749 & 2.376 & 2.377 \\
    & 29 & 7.818  & 2.098 & 2.009 & 6.148 & 4.969
    & 1.963 & 2.294 & 2.301 \\
    & 64 & 14.533 & 3.543 & 2.514 & 1.803 & 4.199
    & 2.911 & 2.111 & 2.111 \\
\bottomrule
\end{tabular*}
\caption{Fixed-pool RMSE on MATH in percentage points
at four generation budgets. All eight rules share the
same calibration labels and use one verification per
evaluation question. Full-rank denotes full-rank minimax.}
\label{tab:fixeddetail}
\end{table*}

The main experiment uses 500 MATH questions
\citep{hendrycks2021math} and their candidate responses
from PRM800K \citep{lightman2024}. We fix a pool of 64 candidates per question and evaluate PRM
and ORM separately on the same pools.

\paragraph{Tied scores.}
Following the fixed-pool implementation of BoN-DR
\citep{schweisthal2026}, we divide each proxy score
$x_{i,r}$ by
$10^{-12}\max(1,\max_r|x_{i,r}|)$
and round to the nearest integer. Candidates assigned
the same integer are tied. Within each tied group, we
average the winning probabilities $W_{n,r}$ and the
verification probabilities $q_r$ separately and use
the ratio of the two averages in Eq.~\eqref{eq:dr}.
Appendix~\ref{app:ties} gives the corresponding
estimator and examines the effect of tie handling.

\paragraph{Calibration.}
We randomly partition the 500 questions into five equal
groups. Each group serves in turn as the set of 100 calibration
questions, leaving 400 questions for evaluation. We
reveal one uniformly sampled label per calibration
question, apply a cubic spline transform with six
quantile knots to the proxy score, and fit an
$L_2$-penalized logistic regression (\texttt{C=1}).
Each split uses 16 independent calibration draws.
All eight verification rules share one calibrator for
a given scorer, split, and draw.

Direct prediction uses only the 100 calibration labels
and substitutes the predictions into Eq.~\eqref{eq:value}.
Each verification rule uses the residuals from 400 additional
evaluation labels to correct the predicted accuracy, for a
total of 500 labels.

\paragraph{Error calculation.}
Let $E_{f,d,n}$ be the conditional MSE for split $f$,
calibration draw $d$, and budget $n$, relative to the
reference curve for that split's evaluation pools.
Equation~\eqref{eq:variance} gives this quantity exactly
for the residual-corrected estimators. For direct
prediction, it equals the squared difference between
the predicted and reference accuracies.
For each method in Table~\ref{tab:main}, we report
\[
 100\max_{1\le n\le64}
 \sqrt{\frac{1}{80}
 \sum_{f=1}^{5}\sum_{d=1}^{16}E_{f,d,n}}.
\]
The five splits rotate the same questions through
calibration and evaluation. The average therefore captures variation in the choice of
calibration questions and labels while holding the candidate
pools fixed.

\begin{figure*}[t]
  \centering
  \includegraphics[width=0.8\textwidth]{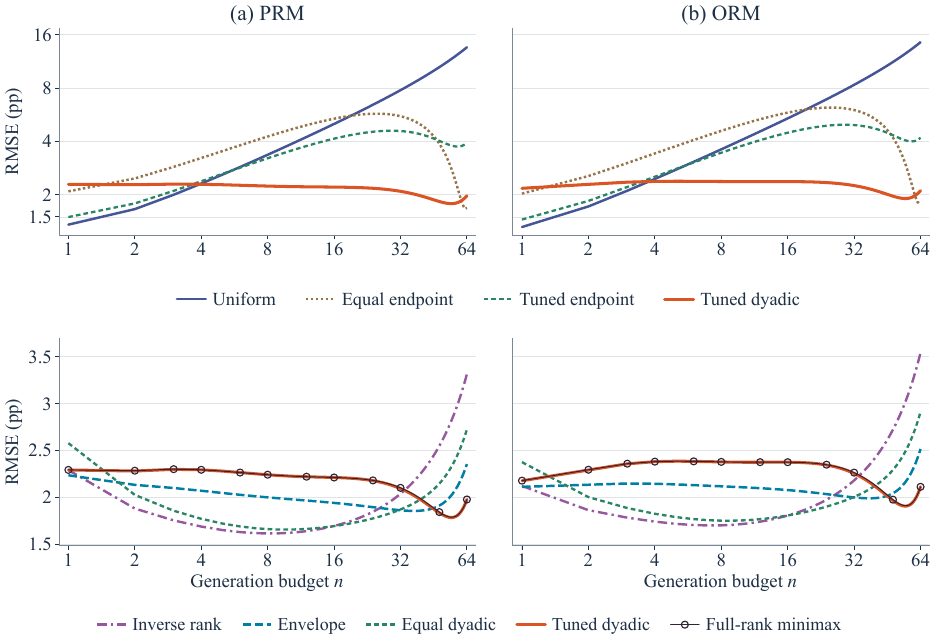}
  \caption{Per-budget RMSE for all eight verification
  rules on MATH with 500 labels. Both rows show tuned
  dyadic sampling for reference. The upper row uses
  logarithmic axes. The lower row uses a linear RMSE
  scale to show smaller differences. The full-rank
  curve includes all 64 budgets, with open circles
  at selected budgets.}
  \label{fig:all-curves}
\end{figure*}

Direct prediction gives a maximum RMSE of 3.424
percentage points for PRM ($n=64$) and 3.505 for
ORM ($n=48$). Table~\ref{tab:fixeddetail} reports
the errors of all eight verification rules at
selected budgets. Figure~\ref{fig:all-curves} gives
the complete curves.

Absolute differences from the BoN-DR implementation were below $3\times10^{-12}$ for uniform verification
weights (32,000 positions per scorer) and
$7\times10^{-13}$ for residual-corrected estimates
(4,500 sampled positions per scorer, including ties)
across all 64 budgets.

\paragraph{Envelope sampling.}
For each rank, envelope sampling uses its largest
winning probability across the evaluation budgets.
Writing $a_r=\max_{1\le n\le L}W_{n,r}$ and
$A=\sum_{r=1}^L a_r$, the verification probability
is $q_r=a_r/A$. Since $W_{n,r}\le a_r$,
\[
 \sum_{r=1}^L\frac{W_{n,r}^2}{q_r}
 = A\sum_{r=1}^L\frac{W_{n,r}^2}{a_r}
 \le A
\]
for every budget $n$. This gives a common upper bound
on the variance coefficients without solving the
minimax problem \citep{tucker2023}.

At $L=64$, envelope sampling assigns 34.7\% of the
verification probability to rank~1, compared with
42.9\% for tuned dyadic sampling. On the fixed MATH pools, envelope sampling yields lower RMSE
than tuned dyadic sampling at budgets 1--44 for PRM and 1--45 for ORM.
Its largest error occurs at $n=64$ for both scorers.

\paragraph{Endpoint mixtures.}
The endpoint mixture selects a subset of size one
with probability $\alpha$ and the full pool otherwise.
Before tie averaging, $q_1=1-\alpha+\alpha/64$ and
$q_r=\alpha/64$ for $r>1$. We use $\alpha=1/2$
or minimize the maximum coefficient in
Eq.~\eqref{eq:design} over $0<\alpha\le1$.
The optimum $\alpha\approx0.853606$ gives
$q_1\approx0.15973$.

To verify the optimum, write $t=q_1$. The coefficient
at budget $n$ is $A_n/t+B_n/(1-t)$, where
\[
 A_n=W_{n,1}^2,
 \qquad
 B_n=63\sum_{r=2}^{64}W_{n,r}^2.
\]
For $n=29$, this coefficient is minimized at
\[
 t=\frac{\sqrt{A_{29}}}
 {\sqrt{A_{29}}+\sqrt{B_{29}}}.
\]
At this value, none of the other 63 coefficients is
larger. The mixture therefore attains the lower bound imposed by
budget 29 alone. Its empirical RMSE also
peaks at this budget for both scorers.

\paragraph{Label budgets.}
For each split and calibration draw, we independently shuffle
the calibration and evaluation questions. We take successively
longer prefixes of the two lists, keeping the ratio of
calibration to evaluation questions at $1:4$. At each size,
all eight designs share the same questions and
calibration labels. We refit the spline, evaluate
against the fully labeled curve for the selected
evaluation questions, and aggregate errors as in
Section~\ref{sec:setup}. Both the calibration set and
the evaluation set therefore grow with the labeling
budget.

\begin{table*}[t]
\centering
\small
\setlength{\tabcolsep}{2pt}
\begin{tabular*}{\textwidth}
{@{\extracolsep{\fill}}cccccccccc@{}}
\toprule
& & & & &
\multicolumn{2}{c}{Endpoint} &
\multicolumn{2}{c}{Dyadic} & \\
\cmidrule(lr){6-7}\cmidrule(lr){8-9}
Scorer & Labels & Uniform & Inverse rank & Envelope &
Equal & Tuned & Equal & Tuned & Full-rank \\
\midrule
PRM & 50  & 55.096 & 13.431 & 9.533 & 23.509 & 18.732
    & 11.036 & 9.158 & 9.158 \\
    & 100 & 34.743 & 8.469  & 6.011 & 14.856 & 11.852
    & 6.959 & 5.916 & 5.916 \\
    & 200 & 22.554 & 5.498  & 3.902 & 9.594  & 7.669
    & 4.518 & 3.871 & 3.871 \\
    & 400 & 15.307 & 3.731  & 2.648 & 6.456  & 5.173
    & 3.066 & 2.592 & 2.592 \\
    & 500 & 13.601 & 3.316  & 2.353 & 5.736  & 4.597
    & 2.724 & 2.297 & 2.299 \\
\midrule
ORM & 50  & 56.974 & 13.889 & 9.857 & 24.082 & 19.209
    & 11.412 & 9.094 & 9.095 \\
    & 100 & 36.192 & 8.823  & 6.262 & 15.515 & 12.367
    & 7.249 & 5.928 & 5.928 \\
    & 200 & 23.897 & 5.826  & 4.135 & 10.279 & 8.207
    & 4.787 & 3.936 & 3.936 \\
    & 400 & 16.339 & 3.983  & 2.827 & 6.997  & 5.595
    & 3.273 & 2.684 & 2.683 \\
    & 500 & 14.533 & 3.543  & 2.514 & 6.212  & 4.969
    & 2.911 & 2.384 & 2.384 \\
\bottomrule
\end{tabular*}
\caption{Maximum per-budget RMSE in percentage points
on MATH. Label counts include calibration and evaluation.
Differences in the text are computed before rounding.}
\label{tab:nestedbudget}
\end{table*}

Across all five labeling budgets, the maximum RMSE
of tuned dyadic sampling stays within 0.002 percentage
points of full-rank minimax
(Table~\ref{tab:nestedbudget}). Envelope sampling
reaches its maximum RMSE at $n=64$ in all ten settings.
The relative advantage of tuned dyadic sampling over
envelope sampling varies with the scorer and the
number of calibration labels.

\paragraph{Calibration uncertainty.}
Within each split, we resample the 16 calibration draws with
replacement, keeping methods and budgets paired. Across 10,000 bootstrap replicates,
we recompute each method's maximum RMSE at 500 labels.

For the difference in maximum RMSE between tuned dyadic and tuned endpoint sampling (dyadic minus endpoint), the
95\% percentile intervals are $[-2.32,-2.28]$
percentage points for PRM and $[-2.60,-2.57]$ for ORM.
For tuned dyadic sampling minus envelope sampling, the
corresponding intervals are $[-0.068,-0.044]$
and $[-0.140,-0.120]$ points.
These intervals measure uncertainty from the finite
number of calibration draws conditional on the
questions, candidate pools, and five fixed splits.

\subsection{Pool resampling}
\label{app:resampling}

\begin{table*}[t]
\centering
\small
\setlength{\tabcolsep}{3pt}
\begin{tabular*}{\textwidth}
{@{\extracolsep{\fill}}cccccccc@{}}
\toprule
$L$ & Scorer & Uniform & Inverse rank & Envelope &
Equal dyadic & Tuned dyadic & Full-rank \\
\midrule
8   & PRM & 3.973  & 1.958 & 1.714 & 1.881 & 1.851 & 1.852 \\
8   & ORM & 4.229  & 2.073 & 1.673 & 1.702 & 1.756 & 1.756 \\
\addlinespace
16  & PRM & 5.726  & 2.278 & 1.917 & 2.123 & 2.008 & 2.004 \\
16  & ORM & 6.413  & 2.527 & 1.908 & 2.050 & 1.916 & 1.917 \\
\addlinespace
32  & PRM & 8.267  & 2.578 & 2.047 & 2.323 & 2.118 & 2.128 \\
32  & ORM & 9.411  & 2.952 & 2.124 & 2.394 & 2.042 & 2.053 \\
\addlinespace
64  & PRM & 11.701 & 2.890 & 2.166 & 2.509 & 2.215 & 2.216 \\
64  & ORM & 13.699 & 3.333 & 2.349 & 2.726 & 2.182 & 2.178 \\
\addlinespace
128 & PRM & 16.399 & 3.110 & 2.261 & 2.744 & 2.307 & 2.308 \\
128 & ORM & 20.293 & 3.704 & 2.560 & 3.030 & 2.290 & 2.290 \\
\bottomrule
\end{tabular*}
\caption{Maximum per-budget RMSE averaged over 16
candidate-pool draws, in percentage points of accuracy.
Each draw uses 1,024 labeling trials with two-fold
cross-fitting.}
\label{tab:pooldetail}
\end{table*}

For the same 500 MATH questions, we retain all 815,632
candidates with correctness labels and both reward scores. The
number of eligible candidates ranges from 152 to 1,860 per
question. In each draw, we sample 128 candidates
uniformly without replacement per question. The
first 8, 16, 32, 64, and 128 candidates form five
nested pools. Ties retain the order of the draw.
All 16 draws use the same 500 questions, and both
scorers share the candidates in each draw.
We compute the reference curve separately within
each pool using Eq.~\eqref{eq:value}.

\paragraph{Cross-fitting.}
Each labeling trial reveals 500 labels, one per
question. To include all questions in the evaluation,
we fix two folds of 250 questions. For each fold,
we fit a predictor of candidate correctness using
labels acquired in the other fold.

The calibrator divides proxy scores in $[0,1]$ into
five equal-width bins and distinguishes rank~1,
the remaining ranks in the top quarter, and all
other ranks. This gives 15 cells. If a cell contains
$a$ correct labels among $b$ observations in the
training fold, and $z$ is the midpoint of its score
bin, its prediction is
\[
 \frac{a+4z}{b+4}.
\]
We exchange the roles of the folds and combine the
estimates from Eq.~\eqref{eq:dr} over all questions.
Each question's prediction is independent of its own
verification draw. Because each fold supplies the labels used to fit the other
fold's predictor, we estimate RMSE by repeating the label
draws and refitting in each trial.

\paragraph{Aggregation over pools.}
For each frozen pool, scorer, and verification rule,
we run 1,024 labeling trials with common uniform
random numbers across designs. Write
$\widehat V_{j,t,n}$ for the estimate at budget $n$
on pool draw $j$ in trial $t$, and $V_{j,n}$ for
the corresponding reference accuracy.

We first compute the RMSE within each pool,
\[
 R_{j,n}=
 100\sqrt{
 \frac{1}{1024}\sum_{t=1}^{1024}
 (\widehat V_{j,t,n}-V_{j,n})^2}.
\]
The quantity reported in Tables~\ref{tab:external}
and~\ref{tab:pooldetail} is
\[
 \frac{1}{16}\sum_{j=1}^{16}
 \max_{1\le n\le L}R_{j,n}.
\]
We thus maximize over budgets separately for each pool and
then average the maxima across pools. The $L=64$ rows use resampled
candidates and cross-fitting by question, whereas
Appendix~\ref{app:fixed} uses fixed candidates
and reserves 100 questions for calibration.

\paragraph{Effect of the mixing weights.}
The largest gap between tuned dyadic sampling and full-rank
minimax is just under 0.012 percentage points, based on
unrounded means across pool draws. It occurs for ORM at
$L=32$.

At $L=8$, equal dyadic weights give lower maximum
RMSE than tuned weights on 12 of the 16 ORM pools.
At $L=32,64,128$, tuned weights give lower maximum
RMSE on every draw for both scorers. At $L=128$,
we compute the percentage reduction from tuning
within each pool and then average the reductions.
This gives 15.91\% for PRM and 24.36\% for ORM.

Envelope sampling has lower average maximum RMSE
than tuned dyadic sampling at all five pool sizes
for PRM and at $L=8,16$ for ORM. For ORM at
$L=32,64,128$, tuned dyadic sampling has lower
average maximum RMSE. Appendix~\ref{app:calibration-effect}
examines the role of the calibrator in the PRM
comparison.

\subsection{Rank selection with calibration labels}
\label{app:residual-design}

The precomputed designs use only the winning probabilities.
Here we test whether using calibration labels to select ranks
improves precision.

We repeat the fixed-pool experiment in
Appendix~\ref{app:fixed} with the same five splits,
16 draws per split, and tie averaging. Each feasible
design uses the same 100 calibration labels and
one verification per evaluation question. We fit
the final predictor on all 100 calibration labels
as before.

\paragraph{Estimating residual second moments.}
To choose the sampling distribution, we estimate squared
residuals $z_i$ by five-fold cross-fitting within the
calibration set. We refit both the spline and the logistic
regression on the training portion of each split. We partition the
100 calibration questions into five consecutive
folds in their original index order.

We group ranks into $1$, $2$--$4$, $5$--$16$,
and $17$--$64$. For each group $g$, let $I_g$
index the calibration labels drawn in that group.
Let $\bar z$ be the mean squared residual over all 100 calibration questions. We set
\[
 \widehat M_r=
 \frac{\sum_{i\in I_g}z_i+\tau\bar z}
 {|I_g|+\tau},
 \qquad r\in g.
\]
The parameter $\tau$ controls shrinkage toward
the overall mean squared residual. We minimize
\[
 \max_{1\le n\le L}
 \sum_{r=1}^L
 \frac{W_{n,r}^2\widehat M_r}{q_r}
\]
over rank probabilities by replacing $W_{n,r}^2$
with $W_{n,r}^2\widehat M_r$ in Eq.~\eqref{eq:dual}.
We use $\tau=4$ and report sensitivity to
$\tau=1,16$ and to estimating each rank separately.
We average the resulting probabilities within ties
before computing the exact conditional MSE.

\begin{table}[t]
\centering
\small
\setlength{\tabcolsep}{3pt}
\begin{tabular*}{\columnwidth}
{@{\extracolsep{\fill}}lrr@{}}
\toprule
Design & PRM & ORM \\
\midrule
Tuned dyadic & 2.297 & 2.384 \\
Full-rank minimax & 2.299 & 2.384 \\
Grouped, $\tau=1$ & 2.587 & 2.607 \\
Grouped, $\tau=4$ & 2.395 & 2.397 \\
Grouped, $\tau=16$ & 2.331 & 2.359 \\
Per rank, $\tau=4$ & 2.367 & 2.394 \\
\midrule
\multicolumn{3}{@{}l}{\emph{Full-label diagnostics}} \\
Residual second moment & 2.388 & 2.499 \\
Exact risk, shared design & 2.166 & 2.212 \\
\bottomrule
\end{tabular*}
\caption{Maximum per-budget RMSE in percentage
points. The last two rows use evaluation labels to
design the sampling distribution and are unavailable
under the labeling budget.}
\label{tab:residual-design}
\end{table}

No tested calibration-based design improves on
full-rank minimax for both scorers
(Table~\ref{tab:residual-design}). Stronger shrinkage
($\tau=16$) lowers ORM error by 0.025 percentage
points relative to full-rank minimax but raises PRM
error by 0.032 points.

As a sensitivity check, we randomly shuffle the
calibration questions before forming the five inner
folds, using seed 20261201. With $\tau=16$, the
grouped design gives maximum RMSEs of 2.335 and
2.361 percentage points for PRM and ORM,
respectively. The conclusion is unchanged.

\paragraph{Full-label diagnostics.}
Two retrospective comparisons clarify the role
of the optimization objective. First, we replace
$\widehat M_r$ in each draw with the mean squared
residual at rank $r$ over the 400 evaluation
questions. Even with these moments, the largest
RMSE occurs at $n=1$ and exceeds that of full-rank
minimax for both scorers.

The second-moment criterion omits the budget-dependent squared
mean in Eq.~\eqref{eq:variance}. It also uses rank
probabilities before averaging within ties.
For example, on ORM the error at $n=64$ falls
from 2.111 to 1.913 percentage points, while the
error at $n=1$ rises from 2.176 to 2.499 points.

Second, for each scorer we optimize one rank
distribution shared across all splits and draws,
minimizing
\[
 \max_{1\le n\le64}
 \frac{1}{80}\sum_{f=1}^{5}
 \sum_{d=1}^{16}E_{f,d,n}(q)
\]
with tie averaging and both terms of
Eq.~\eqref{eq:variance}. This retrospective optimum
measures the room for improvement within the class
of shared rank distributions on these pools.
It does not bound the performance of designs that
vary across calibration draws.

\subsection{Effect of calibration}
\label{app:calibration-effect}

The fixed-pool and resampling experiments differ
in their calibrators, tie rules, and use of held-out
questions. To isolate the effect of the calibrator,
we repeat the PRM comparison on the original pool
and on each of the 16 resampled pools with $L=64$.

Both predictors use the same 100 uniformly collected
calibration labels in each split and draw, leaving
400 questions for evaluation. We hold the tie order fixed within each pool. In this comparison, the
score-and-rank bins of Appendix~\ref{app:resampling}
are fitted on the calibration set, just like the
spline.

\paragraph{Variance comparison.}
For fixed predictions, let
\[
 M_r=\frac{1}{m}\sum_{i=1}^m e_{i,r}^2
\]
be the mean squared residual at rank $r$.
Denote the envelope and tuned dyadic verification
probabilities by $q^E$ and $q^T$, respectively.
The squared mean in Eq.~\eqref{eq:variance} is the same for
both designs and cancels in the comparison. Their difference
in conditional variance, envelope minus tuned
dyadic, is
\[
 \Delta_n=
 \frac{1}{m}\sum_{r=1}^L W_{n,r}^2 M_r
 \left(\frac{1}{q_r^E}-\frac{1}{q_r^T}\right).
\]

At $n=L$, only rank~1 contributes, so
\[
 \Delta_L=
 \frac{M_1}{m}
 \left(\frac{1}{q_1^E}-\frac{1}{q_1^T}\right).
\]
Envelope sampling verifies rank~1 less often
(34.7\% vs.\ 42.9\%). A smaller $M_1$ therefore narrows the variance gap at this
budget. At $n=1$, all ranks contribute
through
\[
 \Delta_1=
 \frac{1}{mL^2}\sum_{r=1}^L M_r
 \left(\frac{1}{q_r^E}-\frac{1}{q_r^T}\right).
\]
The relative precision of the two designs thus
depends on how prediction errors vary across ranks.

\begin{table}[t]
\centering
\small
\setlength{\tabcolsep}{3pt}
\begin{tabular*}{\columnwidth}
{@{\extracolsep{\fill}}llrr@{}}
\toprule
PRM pools & Predictor & Envelope & Tuned dyadic \\
\midrule
Original & Spline & 2.353 & 2.297 \\
         & Bins   & 2.427 & 2.485 \\
\addlinespace
Resampled & Spline & 2.366 & 2.314 \\
          & Bins   & 2.410 & 2.469 \\
\bottomrule
\end{tabular*}
\caption{Maximum RMSE in percentage points at
$L=64$ with matched calibration labels and
evaluation questions. The resampled rows average
the 16 per-pool maxima.}
\label{tab:matched-calibration}
\end{table}

\paragraph{Matched comparison.}
For each pool and budget, we average conditional MSE over five
splits and 16 draws per split. We then take the square root
and report the largest RMSE across budgets.
On the resampled pools, replacing the spline
with bins lowers the mean rank-1 squared residual
from 0.119 to 0.110. Under envelope sampling,
mean RMSE at $n=64$ falls from 2.366 to 2.280
percentage points, while mean RMSE at $n=1$
rises from 2.232 to 2.410 points.

Changing the calibrator reverses the ordering of the two
designs by maximum RMSE on every resampled pool
(Table~\ref{tab:matched-calibration}). Tuned dyadic
sampling gives lower maximum RMSE with spline
calibration, and envelope sampling gives lower
maximum RMSE with score-and-rank binning. The
original pool shows the same reversal.

The minimax criterion in Section~\ref{sec:design}
uses no information about the residual profile
$M_r$. Calibration can therefore change both
the budget at which the largest error occurs and
the verification rule with the lowest maximum
RMSE on a particular pool.

\section{Cross-task evaluation}
\label{app:cross}

\subsection{Mathematical reasoning}
\label{app:math}

\begin{table*}[t]
\centering
\small
\setlength{\tabcolsep}{2.5pt}
\begin{tabular*}{\textwidth}
{@{\extracolsep{\fill}}lcccccccc@{}}
\toprule
Benchmark or generator & Scorer & Questions &
Uniform & Inverse rank & Envelope &
Equal dyadic & Tuned dyadic & Full-rank \\
\midrule
GSM8K
& 7B  & 1,319 & 4.99  & 1.29 & 1.16 & 1.57 & 1.20 & 1.19 \\
& 72B & 1,319 & 4.22  & 1.40 & 1.18 & 1.59 & 1.17 & 1.16 \\
\addlinespace
MATH-500
& 7B  & 500 & 10.43 & 2.44 & 1.93 & 2.29 & 1.96 & 1.98 \\
& 72B & 500 & 9.60  & 2.20 & 1.88 & 2.13 & 1.93 & 1.95 \\
\addlinespace
Minerva Math
& 7B  & 272 & 27.86 & 5.78 & 4.07 & 4.81 & 3.83 & 3.83 \\
& 72B & 272 & 27.11 & 5.89 & 4.04 & 4.73 & 3.66 & 3.65 \\
\addlinespace
Gaokao 2023 (en)
& 7B  & 385 & 15.39 & 3.87 & 2.71 & 3.17 & 2.49 & 2.46 \\
& 72B & 385 & 15.37 & 3.62 & 2.60 & 2.98 & 2.40 & 2.41 \\
\addlinespace
OlympiadBench
& 7B  & 675 & 16.01 & 3.49 & 2.40 & 2.83 & 2.10 & 2.11 \\
& 72B & 675 & 15.93 & 3.47 & 2.42 & 2.79 & 2.14 & 2.15 \\
\addlinespace
College Math
& 7B  & 2,818 & 6.94 & 1.58 & 1.11 & 1.30 & 0.98 & 0.98 \\
& 72B & 2,818 & 7.05 & 1.57 & 1.14 & 1.28 & 0.98 & 0.98 \\
\addlinespace
MMLU-STEM
& 7B  & 3,018 & 5.33 & 1.30 & 1.14 & 1.29 & 1.13 & 1.15 \\
& 72B & 3,018 & 3.95 & 1.02 & 1.04 & 1.11 & 1.04 & 1.04 \\
\midrule
H4 / 1B
& PRM & 371 & 24.48 & 4.97 & 3.55 & 4.22 & 3.42 & 3.43 \\
H4 / 3B
& PRM & 371 & 22.09 & 4.91 & 3.51 & 4.07 & 3.34 & 3.35 \\
\bottomrule
\end{tabular*}
\caption{Maximum per-budget RMSE on mathematical
reasoning benchmarks, in accuracy percentage points.
For AceMath, 7B and 72B denote scorer sizes. For H4,
1B and 3B denote generator sizes. Both H4 rows use the
RLHFlow process reward model Llama3.1-8B-PRM-Deepseek-Data.
All pools contain 64 responses.}
\label{tab:mathdetail}
\end{table*}

\paragraph{AceMath.}
AceMath-RewardBench \citep{liu2025} contains 8,987
questions across seven benchmarks. Eight generators
each contribute eight responses to each pool of 64.
Two reward models, AceMath-7B-RM and AceMath-72B-RM,
rank the same pools and share the correctness labels
supplied with the data. The 14 benchmark--scorer settings thus cover 575,168 candidate
responses shared by the two scorers.

For each setting, we compare the exact fixed-pool $V_8$ from
Eq.~\eqref{eq:value} with the published Best-of-8 accuracy
averaged over 100 random seeds. The largest absolute
difference is 0.0984 percentage points.

\paragraph{H4.}
The H4 pools contain responses to MATH-500 generated
by Llama-3.2-1B-Instruct and Llama-3.2-3B-Instruct
\citep{beeching2024}. Each model's archived run with
seed~0 contains 256 responses per question. We sample
64 without replacement using a seed determined by
the question ID. Both models use the same questions
and sampled candidate positions. We rank each model's responses by the archived process reward
score for the final step.

Before examining the candidates, we select the
371 questions common to both models whose reference
answers can be parsed as integers, terminating
decimals, or explicit fractions. We extract the
last complete \verb|\boxed{...}| answer from each
solution and check equality using exact rational
arithmetic. A missing or unparseable answer scores
zero. The parsing rates are 82.31\% for the 1B
model and 90.24\% for the 3B model. Accuracy
therefore requires both the specified format and
a numerically correct answer.

\paragraph{Evaluation protocol.}
For each setting, we fix two folds by question
and reveal one label per question in each trial.
For AceMath, we convert all proxy scores within
each benchmark--scorer pair to empirical percentiles.
For H4, we use the original step scores in $[0,1]$.

The calibrator uses five equal-width score bins
crossed with three rank groups covering rank~1,
ranks~2--16, and ranks~17--64. If a cell in the
opposite fold has $a$ correct answers among $b$
labels and its score-bin midpoint is $z$, its
prediction is $(a+4z)/(b+4)$. We fit the predictor using only labels from the opposite fold
in the current trial. We then use the observed residuals on
the held-out fold to correct the predicted accuracy via
Eq.~\eqref{eq:dr}.

With questions and pools fixed, we draw 1,024
independent sets of labels, sharing the underlying
uniform random numbers across methods. At each
budget, we average the squared error of the full
estimate over trials and take the square root.
We then report the maximum over budgets.

\paragraph{Results across benchmarks.}
Table~\ref{tab:mathdetail} gives the individual
results underlying Table~\ref{tab:external}.
Across the 14 AceMath settings, tuning the dyadic
weights reduces maximum RMSE by 6.25\% to 26.41\%
relative to equal weighting. The median reduction
is 22.12\%, using the unrounded values.

The median maximum RMSE across AceMath settings
is 1.91 percentage points for envelope sampling
and 1.95 for tuned dyadic sampling. In paired comparisons within each setting, tuned dyadic
sampling has lower maximum RMSE in 11 of the 14 settings.

Across all 14 AceMath settings and both H4
generators, the maximum RMSEs of tuned dyadic
sampling and full-rank minimax differ by at most
0.03 percentage points.

\paragraph{Fixed predictors.}
With a fixed midpoint prediction $h=1/2$ in place
of cross-fitting, Eq.~\eqref{eq:variance} gives the
exact conditional risk of each design. In all
14 AceMath settings, maximum RMSE then differs by
less than 0.00030 percentage points between tuned
dyadic sampling and full-rank optimization. Using
the score percentile directly as the prediction
also keeps the largest difference below 0.0023
percentage points.

\subsection{Expert summary ratings}
\label{app:expert}

\begin{table*}[t]
\centering
\small
\setlength{\tabcolsep}{3pt}
\begin{tabular*}{\textwidth}
{@{\extracolsep{\fill}}lcccccccc@{}}
\toprule
Scorer & $V_1$ & $V_{16}$ & Uniform &
Inverse rank & Envelope & Equal dyadic &
Tuned dyadic & Full-rank \\
\midrule
BARTScore-CNN
& 78.27 & 89.15 & 8.26 & 2.62 & 2.59 & 2.95 & 2.73 & 2.71 \\
PRISM
& 78.27 & 86.60 & 7.42 & 2.56 & 2.64 & 3.03 & 2.73 & 2.73 \\
ROUGE-2 F
& 78.27 & 82.85 & 8.64 & 2.83 & 2.52 & 2.89 & 2.65 & 2.63 \\
\bottomrule
\end{tabular*}
\caption{Expert scores and maximum per-budget RMSE
for summary evaluation. $V_1$ and $V_{16}$ use the
full expert panel. The remaining columns give maximum
RMSE with two-fold residual correction. All entries
are in points on the 0--100 scale.}
\label{tab:summarydetail}
\end{table*}

SummEval \citep{fabbri2021} contains 100 news
articles, each with 16 system summaries and three
expert rating forms per summary. Each expert scores
coherence, factual consistency, fluency, and relevance
on a 1--5 scale. If $\bar y$ is the mean of the four
scores, we set $Y=(\bar y-1)/4$ and multiply results
by 100 for reporting.

For each article, we select one summary and then draw one of
its three expert rating forms uniformly at random. Each trial
thus reveals 100 rating forms. The reference curve
uses all 4,800 forms. At each budget $n$, it gives
the expected mean expert score of the summary
selected from $n$ system summaries drawn without
replacement.

\paragraph{Scorers and calibration.}
We use the precomputed scores released with
BARTScore \citep{yuan2021bartscore} for all three
scorers. BARTScore-CNN and PRISM
\citep{thompson2020prism} condition on the source
article, and ROUGE-2 F \citep{lin2004rouge} uses
the reference summary. Ties are broken in an order
determined by the article and system IDs.

We split the articles into two folds of 50 and
estimate mean ratings separately for ranks 1--2,
3--6, and 7--16, adding four pseudo-observations
of $1/2$ to each group. In each of 4,096 independent trials, we fit the predictor for
each fold using the forms revealed in the other fold. All six
designs share the random numbers used to draw ranks and
experts. The reported RMSE reflects both sources of
randomness.

\paragraph{Random expert selection.}
For a fixed prediction $h_{i,r}$, let $\bar Y_{i,r}$
and $v_{i,r}$ be the mean and population variance
of the three normalized expert ratings for summary
$r$ of article $i$. In the first term of
Eq.~\eqref{eq:variance}, the squared residual
$e_{i,r}^2$ becomes
\[
 (\bar Y_{i,r}-h_{i,r})^2+v_{i,r}.
\]
The residual in the second term is
$\bar Y_{i,r}-h_{i,r}$. Even when a budget always returns the same summary, the choice
of expert can still contribute to estimation error.

\paragraph{Comparison of verification rules.}
In these trials, envelope sampling has the lowest estimated
maximum RMSE for BARTScore-CNN and ROUGE-2 F, at 2.59 and 2.52
rating points, respectively. For PRISM, inverse-rank sampling
has the lowest estimated maximum RMSE, at
2.56 points (Table~\ref{tab:summarydetail}).
For all three scorers, the maximum RMSE of tuned
dyadic sampling is within 0.02 points of full-rank
minimax.

To quantify Monte Carlo uncertainty, we resample paired trials
with replacement 2,000 times. In each replicate, we recompute
each method's RMSE at all 16 budgets and take the maximum. For envelope minus tuned dyadic sampling,
the 95\% percentile intervals are
$[-0.180,-0.096]$ points for BARTScore-CNN,
$[-0.139,-0.047]$ for PRISM, and
$[-0.176,-0.081]$ for ROUGE-2 F.

For envelope minus inverse-rank sampling, the
corresponding intervals are $[-0.088,0.037]$,
$[0.013,0.155]$, and $[-0.389,-0.221]$ points.
The small difference between these two rules for
BARTScore-CNN is therefore within the simulation
uncertainty. All intervals condition on the
articles, candidate summaries, and expert panel.

\paragraph{How rank allocation affects the endpoints.}
Inverse-rank sampling assigns 29.6\% of labels to
rank~1 and 42.9\% to ranks~2--6. The corresponding
probabilities are 42.1\% and 30.9\% for envelope
sampling, and 50.5\% and 23.6\% for tuned dyadic
sampling.

At $n=1$, all 16 ranks contribute equally to the
reference score. At $n=16$, only rank~1 contributes.
Relative to tuned dyadic sampling, both inverse-rank
and envelope sampling reduce error at the first
endpoint and increase it at the second for all
three scorers (Table~\ref{tab:summary-endpoints}).

\begin{table*}[t]
\centering
\small
\setlength{\tabcolsep}{4pt}
\begin{tabular*}{\textwidth}
{@{\extracolsep{\fill}}lcccccc@{}}
\toprule
& \multicolumn{2}{c}{Inverse rank}
& \multicolumn{2}{c}{Envelope}
& \multicolumn{2}{c}{Tuned dyadic} \\
\cmidrule(lr){2-3}
\cmidrule(lr){4-5}
\cmidrule(lr){6-7}
Scorer & $n=1$ & $n=16$ &
$n=1$ & $n=16$ & $n=1$ & $n=16$ \\
\midrule
BARTScore-CNN & 2.62 & 2.13 & 2.59 & 1.61 & 2.73 & 1.38 \\
PRISM         & 2.56 & 2.03 & 2.64 & 1.53 & 2.73 & 1.32 \\
ROUGE-2 F     & 2.50 & 2.83 & 2.52 & 2.17 & 2.65 & 1.86 \\
\bottomrule
\end{tabular*}
\caption{Endpoint RMSE on the 0--100 scale using
the same 4,096 paired labeling trials as
Table~\ref{tab:summarydetail}.}
\label{tab:summary-endpoints}
\end{table*}

For BARTScore-CNN and PRISM, all three designs
attain their maximum RMSE at $n=1$. For ROUGE-2 F,
inverse-rank sampling peaks at $n=16$, while
envelope and tuned dyadic sampling still peak
at $n=1$. For this scorer, envelope sampling retains most of the
improvement at $n=1$ while assigning enough probability to
rank~1 to keep RMSE at $n=16$ below the error at the first
endpoint.

\paragraph{Prediction error and expert disagreement.}
To separate the two sources of error, we draw 65,536 sets of
ranks using seed 731903 and average analytically over expert
choices.
Conditional on the sampled ranks, the bin counts are
fixed and the cross-fitted estimate is affine in
the observed ratings. We obtain the conditional mean by replacing each observed
rating with the corresponding panel mean. For the conditional
variance, we multiply each within-summary expert variance by
the square of the corresponding rating coefficient and sum
over articles. Each
coefficient includes the rating's contribution
to the opposite fold's predictions.

Let $\mathbf R$ denote the vector of sampled ranks.
The MSE at each budget decomposes as
\begin{align*}
\mathbb E[(\widehat V_n-V_n)^2]
&=
\mathbb E_{\mathbf R}\!\left[
  \bigl(\mathbb E[\widehat V_n\mid\mathbf R]
  -V_n\bigr)^2
\right] \\
&\qquad +
\mathbb E_{\mathbf R}\!\left[
  \operatorname{Var}(\widehat V_n\mid\mathbf R)
\right].
\end{align*}
The first term measures error from rank sampling
after averaging over experts. The second measures
the additional error from selecting one expert
per summary.

\begin{table*}[t]
\centering
\small
\setlength{\tabcolsep}{4pt}
\begin{tabular*}{\textwidth}
{@{\extracolsep{\fill}}lcccccc@{}}
\toprule
& \multicolumn{2}{c}{Inverse rank}
& \multicolumn{2}{c}{Envelope}
& \multicolumn{2}{c}{Tuned dyadic} \\
\cmidrule(lr){2-3}
\cmidrule(lr){4-5}
\cmidrule(lr){6-7}
Scorer & Rank & Expert & Rank & Expert & Rank & Expert \\
\midrule
BARTScore-CNN & 2.83 & 1.78 & 1.37 & 1.24 & 0.89 & 1.03 \\
PRISM         & 2.48 & 1.58 & 1.30 & 1.10 & 0.89 & 0.92 \\
ROUGE-2 F     & 6.22 & 1.92 & 3.44 & 1.34 & 2.41 & 1.11 \\
\bottomrule
\end{tabular*}
\caption{Contributions of rank sampling and expert
selection to MSE at $n=16$, in squared rating points
on the 0--100 scale. Estimates use 65,536 rank draws
with expert choices integrated out.}
\label{tab:expert-decomposition}
\end{table*}

Under inverse-rank sampling, the mean squared
discrepancy between the cross-fitted prediction
averaged over training experts and the panel mean
at rank~1 is 0.0118, 0.0102, and 0.0260 for
BARTScore-CNN, PRISM, and ROUGE-2 F, respectively,
on the normalized scale. Across ranks~7--16, it
averages 0.0358, 0.0381, and 0.0337. Mean rank-1
expert variances are much closer, at 0.0051,
0.0046, and 0.0055.

At $n=16$, the contribution of rank sampling to
MSE under inverse-rank sampling is 6.22 squared
points for ROUGE-2 F, compared with 2.83 for
BARTScore-CNN and 2.48 for PRISM
(Table~\ref{tab:expert-decomposition}).
The contributions from expert selection range
from 1.58 to 1.92 squared points. Most of the additional endpoint MSE for ROUGE-2 F comes from
rank sampling, consistent with the larger prediction errors
for the top-ranked summary.

\subsection{Tied scores}
\label{app:ties}

Table~\ref{tab:mathdetail} uses a tie order fixed
independently of the labels and computes the
reference curve for that order. If deployment breaks ties uniformly at random, we can instead
average the probabilities within each tie group.

If a group occupies the set of ranks $G$, the
winning and verification probabilities of each
candidate in it are
\[
 \bar W_{n,G}=
 \frac{1}{|G|}\sum_{r\in G}W_{n,r},
 \qquad
 \bar q_G=
 \frac{1}{|G|}\sum_{r\in G}q_r.
\]
We verify each candidate in the group with
probability $\bar q_G$. Equation~\eqref{eq:dr}
then uses $\bar W_{n,G}$ in the prediction term
and $\bar W_{n,G}/\bar q_G$ in the residual term.
Its expectation over verification draws equals
the reference accuracy averaged over tie orders.

Across all settings and budgets, the largest
absolute change in accuracy from averaging ties
is 0.37 percentage points on AceMath and 1.05
on H4. The highest score is tied on 71.97\%
of questions for the H4 1B generator and 70.89\%
for the 3B generator.

With $h=1/2$ and full-rank optimization, maximum
RMSE under a fixed tie order is 3.450 and 3.465
percentage points for the two H4 models,
respectively. Averaging the winning and
verification probabilities within each tie group
gives 3.186 and 3.162 points. Each error is measured
against the reference curve for its own tie rule.
Comparisons at large budgets therefore require
specifying how the scorer resolves ties at the top.
\section{Deployment decisions}
\label{app:decisions}

We examine two uses of estimated Best-of-$N$ curves in
deployment. Given a cost per candidate, how well can we choose
a scorer and generation budget? At a fixed budget, how
precisely can we estimate the accuracy difference between two
scorers?
Both tasks use one verified response per question.

\subsection{Shared labels}
\label{app:shared}

We use the 500 MATH questions from PRM800K and
64 candidates per question \citep{lightman2024}.
We align PRM and ORM records by question and candidate
ID. Both rankings retain the archived tie order.
The fixed-pool experiment in Appendix~\ref{app:fixed}
instead averages within ties.

Let $j$ identify the same candidate in both rankings and $r$
denote its position in a given ranking. Write $r_{i,s}(j)$
for the rank of candidate $j$ on question $i$
under scorer $s$, with rank~1 highest.
By Eq.~\eqref{eq:winner}, its winning probability is
\[
 w_{i,s,n,j}=W_{n,r_{i,s}(j)}.
\]
Both scorers share the correctness label $Y_{i,j}$.

\paragraph{Verification across rankings.}
For each single-scorer rank distribution $q$, we
choose PRM or ORM with equal probability and then
draw a candidate according to its rank under the
chosen scorer. Candidate $j$ therefore has marginal
verification probability
\[
 \pi_{i,j}
 =\tfrac12 q_{r_{i,\mathrm{PRM}}(j)}
 +\tfrac12 q_{r_{i,\mathrm{ORM}}(j)}.
\]
This construction applies to uniform, inverse-rank,
envelope, equal dyadic, tuned dyadic, and full-rank
minimax sampling. For uniform sampling, the choice
of scorer has no effect.

Let $J_i$ be the candidate verified on question $i$.
For every scorer and budget, the prediction term
in Eq.~\eqref{eq:dr} is
\[
 \sum_{j=1}^L w_{i,s,n,j}h_{i,j},
\]
and the residual correction is
\[
 \frac{w_{i,s,n,J_i}}{\pi_{i,J_i}}
 (Y_{i,J_i}-h_{i,J_i}).
\]
The denominator includes both ways of selecting the candidate,
regardless of which scorer was drawn.
Averaging over questions estimates all 128
scorer--budget configurations from 500 labels.

\paragraph{Cross-fitting.}
For configuration selection, each labeling trial
uses two-fold cross-fitting by question. We group
each ranking into ranks 1, 2--4, 5--16, and 17--64.
Crossing these groups gives 16 cells. We further
split each cell according to whether the question's
mean ORM score exceeds the median across the
500 questions, giving 32 cells in total.

A cell with $u$ correct answers among $t$ training
labels predicts $(u+2)/(t+4)$ in the opposite fold.
We exchange the roles of the folds and combine the
estimates over all 500 questions. Both scorers and
all budgets use the same predictions and verified
labels within a trial.

\subsection{Deployment costs}
\label{app:costs}

\begin{table*}[t]
\centering
\small
\setlength{\tabcolsep}{4pt}
\begin{tabular*}{\textwidth}
{@{\extracolsep{\fill}}lcccccc@{}}
\toprule
& & \multicolumn{5}{c}{
Cost per candidate $c$ (accuracy percentage points)} \\
\cmidrule(lr){3-7}
Verification design & Max.\ RMSE &
0.025 & 0.10 & 0.25 & 0.50 & 1.00 \\
\midrule
Uniform
& 17.191 & 1.240 & 1.637 & 3.880 & 3.546 & 0.776 \\
Inverse rank
& 4.949 & 0.865 & 1.230 & 1.061 & 0.507 & 0.275 \\
Envelope
& 3.654 & 0.901 & 1.152 & 0.918 & 0.562 & 0.310 \\
Equal dyadic
& 4.204 & 0.868 & 1.166 & 0.952 & 0.528 & 0.284 \\
Tuned dyadic
& 3.175 & 0.953 & 1.107 & 0.907 & 0.608 & 0.347 \\
Full-rank mixture
& 3.173 & 0.963 & 1.109 & 0.906 & 0.606 & 0.347 \\
Joint design for both rankings
& 3.156 & 0.985 & 1.115 & 0.914 & 0.660 & 0.396 \\
\midrule
Fixed PRM at $n=8$ (zero labels)
& --- & 6.114 & 3.223 & 1.217 & 0.157 & 0.297 \\
\bottomrule
\end{tabular*}
\caption{Maximum per-configuration RMSE and mean
utility loss at five deployment costs, in percentage
points, over 4,096 labeling trials. The maximum RMSE
is taken over all 128 configurations. The last five
columns give the loss in true utility after selecting
a configuration by estimated utility. The final row
uses a fixed configuration without collecting labels.}
\label{tab:decisiondetail}
\end{table*}

For fixed-pool accuracy $V_{s,n}$, define the utility
of scorer $s$ at generation budget $n$ as
\[
 U_c(s,n)=100V_{s,n}-cn,
\]
where $c$ is the cost per generated candidate in
accuracy percentage points. We use the same cost
for both scorers.

Each trial selects the configuration with the highest
estimated utility,
\[
 (\hat s,\hat n)
 \in\arg\max_{s,n}
 \{100\widehat V_{s,n}-cn\},
\]
breaking exact ties in favor of PRM and then the
smaller budget. The full labels give the resulting
utility loss
\[
 \max_{s,n}U_c(s,n)-U_c(\hat s,\hat n).
\]

For each verification design, we run 4,096 labeling
trials and refit the predictor in each trial.
Table~\ref{tab:decisiondetail} reports the mean
utility loss at five costs and the largest RMSE
over the 128 configurations. Because the questions and candidate pools are fixed, the only
source of variation across trials is the verification draw for
each question.

\paragraph{Configuration selection.}
At all five costs, the optimal scorer under full labeling is
PRM. In order of increasing cost $c$ from 0.025 to 1.00, the
optimal budgets are 64, 31, 16, 10, and 6, respectively. Tuned dyadic sampling reduces maximum
RMSE from 17.191 to 3.175 percentage points relative
to uniform verification. Its mean utility loss is
lower than that of uniform verification at all five
costs and differs from that of the full-rank mixture
by at most 0.011 points.

At $c=0.25$, tuned dyadic sampling loses 0.907
percentage points on average, with a Monte Carlo
standard error of 0.016. It selects the optimal
scorer in 61.35\% of trials and the optimal
scorer--budget configuration in 4.83\%. Its utility
comes within 0.25 points of the optimum in 33.94\%
of trials.

\paragraph{Estimation error and utility loss.}
A lower maximum RMSE need not yield lower utility
loss at every cost. For example, envelope sampling
has a higher maximum RMSE than tuned dyadic sampling
but gives lower mean utility loss at $c=0.025$,
$0.50$, and $1.00$. Inverse-rank sampling gives
the lowest estimated mean loss among the verification rules
at these three costs.

The fixed choice of PRM at $n=8$ illustrates the
role of the utility curve. At $c=0.50$, it loses
only 0.157 percentage points because the optimum
is nearby at $n=10$. At $c=0.025$, the optimal
budget is 64 and the same fixed choice loses
6.114 points. The cost of a selection error depends on how far the chosen
configuration falls below the optimum in true utility.

\paragraph{Joint optimization across rankings.}
The joint design in Table~\ref{tab:decisiondetail}
uses both rankings to determine a verification
distribution for each question. It minimizes
\[
 \max_{s,n}\frac{1}{m}
 \sum_{i=1}^m\sum_{j=1}^L
 \frac{w_{i,s,n,j}^2}{\pi_{i,j}},
\]
subject to $\pi_{i,j}\ge0$ and
$\sum_j\pi_{i,j}=1$ for each question.

Let $\lambda_{s,n}$ be nonnegative configuration
weights summing to one. For fixed weights, the
Cauchy--Schwarz argument in Eq.~\eqref{eq:dual}
gives
\[
 \pi_{i,j}\propto
 \sqrt{\sum_{s,n}\lambda_{s,n}w_{i,s,n,j}^2},
\]
with normalization within each question.
For these fixed rankings, the numerical dual and primal bounds
place the optimal coefficient in $[3.39198,3.39199]$.
The equal mixture of the two single-scorer
full-rank designs has coefficient approximately
4.30294.

These bounds concern the variance coefficient
for the midpoint estimator. With cross-fitted
predictions, the observed maximum RMSE decreases
from 3.173 percentage points for the full-rank
mixture to 3.156 for the joint design. The
corresponding change in mean utility loss depends
on the deployment cost.

\subsection{Scorer differences}
\label{app:contrast}

When the goal is to compare two scorers at the
same generation budget, the quantity of interest
is the accuracy difference
\[
 \Delta_n=
 V_{\mathrm{PRM},n}-V_{\mathrm{ORM},n}.
\]
Define
\(
 d_{i,n,j}=
 w_{i,\mathrm{PRM},n,j}
 -w_{i,\mathrm{ORM},n,j},
\)
so $\sum_j d_{i,n,j}=0$ on each question.

At $n=1$, both scorers return a uniformly drawn
candidate, giving $\Delta_1=0$. A candidate at
the same rank under both scorers has
$d_{i,n,j}=0$ at every budget. This holds for
1,010 of the 32,000 candidate positions. The two
scorers also share the top-ranked response on
47 of the 500 questions.

\paragraph{Estimating the difference.}
Replacing the winning probabilities in
Eq.~\eqref{eq:dr} by $d_{i,n,j}$ gives
\[
\begin{aligned}
 \widehat\Delta_n
 =\frac{1}{m}\sum_{i=1}^m\Biggl[
 &\sum_{j=1}^L d_{i,n,j}h_{i,j}\\
 &+\frac{d_{i,n,J_i}}{\pi_{i,J_i}}
 (Y_{i,J_i}-h_{i,J_i})
 \Biggr].
\end{aligned}
\]
For predictions $h_{i,j}$ fixed before verification,
write $e_{i,j}=Y_{i,j}-h_{i,j}$. With independent
verification draws across questions, the conditional
variance is
\[
\begin{aligned}
 \operatorname{Var}(\widehat\Delta_n)
 =\frac{1}{m^2}\sum_i\Biggl[
 &\sum_{j:\pi_{i,j}>0}
 \frac{d_{i,n,j}^2e_{i,j}^2}{\pi_{i,j}}\\
 &-\biggl(\sum_jd_{i,n,j}e_{i,j}\biggr)^2
 \Biggr].
\end{aligned}
\]

Candidate $j$ requires positive verification
probability if $d_{i,n,j}\ne0$ at any budget.
Candidates with $d_{i,n,j}=0$ at every budget
can be omitted.

\paragraph{A design for scorer differences.}
Because the two scorers share a verified label, their
contributions can cancel. We account for this cancellation by
optimizing the verification probabilities directly for the
accuracy difference.

The resulting design minimizes
\[
 \max_{1\le n\le L}
 \frac{1}{m}\sum_{i=1}^m
 \sum_{j:\pi_{i,j}>0}
 \frac{d_{i,n,j}^2}{\pi_{i,j}}
\]
under the support condition above and the
per-question probability constraints.
For nonnegative budget weights $\lambda_n$
summing to one, the corresponding allocation is
\[
 \pi_{i,j}\propto
 \sqrt{\sum_{n=1}^L\lambda_n d_{i,n,j}^2},
\]
with normalization within each question whenever
the normalizing constant is positive. The numerical dual and primal bounds place the optimal
coefficient in $[5.00439,5.00441]$.

\begin{table}[t]
\centering
\small
\setlength{\tabcolsep}{2pt}
\begin{tabular*}{\columnwidth}
{@{\extracolsep{\fill}}lcc@{}}
\toprule
Design & Midpoint & Mean percentile \\
\midrule
Uniform
& 24.032 (64) & 22.124 (64) \\
Inverse-rank mixture
& 8.699 (64) & 7.948 (64) \\
Envelope mixture
& 6.891 (64) & 6.285 (64) \\
Equal dyadic mixture
& 7.568 (64) & 6.909 (64) \\
Tuned dyadic mixture
& 6.205 (64) & 5.654 (64) \\
Full-rank mixture
& 6.205 (64) & 5.654 (64) \\
Design for the difference
& 4.999 (2) & 4.890 (4) \\
\bottomrule
\end{tabular*}
\caption{Maximum per-budget RMSE of the accuracy
difference, in percentage points, computed from
the exact conditional variance. Parentheses give
the budget attaining the maximum. Each mixture
weights the two scorers equally.}
\label{tab:contrastdetail}
\end{table}

\paragraph{Fixed predictions.}
Table~\ref{tab:contrastdetail} compares two predictors
fixed before verification. The first uses the
constant $h_{i,j}=1/2$. The second averages the
candidate's rank percentiles under the two scorers,
with percentile $(L-r+1/2)/L$ when rank~1 is best.
For each predictor and design, we compute RMSE
exactly from the conditional variance.

With midpoint prediction, tuned dyadic sampling
reduces maximum RMSE from 24.032 percentage points
under uniform verification to 6.205 points.
Optimizing directly for the difference further
reduces it to 4.999 points. With the mean rank
percentile predictor, the corresponding errors
are 22.124, 5.654, and 4.890 points.

All six designs based on individual rankings
reach their maximum RMSE at $n=64$. The design
for the difference shifts the maximum to $n=2$
under midpoint prediction and $n=4$ under mean
rank percentile prediction.

\paragraph{Magnitude of the scorer differences.}
At $n=2,4,8,16,32,64$, the accuracy differences
between PRM and ORM are $-0.233$, $-0.032$,
$+0.571$, $+1.184$, $+1.542$, and $+1.200$
percentage points, respectively.

With the mean rank percentile predictor, the design optimized
for the difference has an RMSE of 4.331 percentage points at
$n=64$. The true PRM advantage is 1.200 points. Even with a design tailored to
the comparison, the estimation error can exceed
the difference between the two scorers at this
labeling budget. The probability of identifying
the better scorer also depends on the distribution
of the estimation error.

As a numerical check, we use midpoint prediction and the
design optimized for the difference. We run 2,048 independent
labeling trials at each of $n=2,4,16,64$. The empirical RMSEs are within two
Monte Carlo standard errors of the analytical
values at all four budgets.

\end{document}